\documentclass[10pt,twocolumn,letterpaper]{article}

\usepackage{cvpr}              

\usepackage{booktabs,tabularx,array}
\usepackage[table]{xcolor}
\usepackage{algorithm}
\usepackage{algpseudocode}
\newcommand{\method}{HS-CVR\xspace}

\definecolor{cvprblue}{rgb}{0.21,0.49,0.74}
\usepackage[pagebackref,breaklinks,colorlinks,allcolors=cvprblue]{hyperref}

\def\confName{CVPR}
\def\confYear{2027}

\title{HS-CVR: Test-Time Scaling with World Models for Spatial Reasoning}

\author{
Jiaqi Wei$^{1,3,\dagger,\ddagger}$,
Long Qian$^{1,2,\dagger}$,
Bingke Zhu$^{1,2,*}$,
Yingying Chen$^{1,2}$,
Jinqiao Wang$^{1,2,4}$
\\[6pt]
$^{1}$Foundation Model Research Center, Institute of Automation, Chinese Academy of Sciences
\\
$^{2}$School of Future Technology, University of Chinese Academy of Sciences
\\
$^{3}$School of Engineering, Cardiff University
\\
$^{4}$Wuhan AI Research
\\[6pt]
{\tt\small WeiJ16@cardiff.ac.uk, qianlong2024@ia.ac.cn}
\\
{\tt\small \{bingke.zhu,yingying.chen,jqwang\}@nlpr.ia.ac.cn}
}

\begin{document}
\maketitle

\begingroup
\renewcommand{\thefootnote}{\fnsymbol{footnote}}

\footnotetext[1]{Corresponding author.}

\footnotetext[2]{These authors contributed equally.}

\footnotetext[3]{Work done during an internship at the Foundation Model Research Center, Institute of Automation, Chinese Academy of Sciences.}

\endgroup

\begin{abstract}
Vision-language models (VLMs) have enhanced spatial reasoning by leveraging world models to synthesize novel views. However, existing methods still face challenges in determining what to observe during visual exploration and how to effectively utilize the generated observations. To address these challenges, we propose HS-CVR, a test-time scaling framework that integrates hypothesis-guided visual exploration with counterfactual view refinement. Specifically, we introduce Hypothesis-Guided Camera Search to explore viewpoints that distinguish competing spatial hypotheses, and Counterfactual View Refinement to evaluate and refine generated views through matched moving and stationary camera observations. We additionally introduce RefS-Bench to systematically evaluate compositional spatial reasoning under real-world viewpoint changes. Experiments on SAT-Real and RefS-Bench demonstrate that our method outperforms existing approaches while retaining substantially fewer generated views for question answering and maintaining competitive inference latency. Our code and benchmark will be publicly released.
\end{abstract}
\section{Introduction}
\label{sec:intro}
Spatial reasoning is a fundamental capability of visual intelligence, enabling the understanding of object relationships and spatial configurations in three-dimensional environments~\cite{ray2024sat}. It involves reasoning about relative positions, orientations, and reference frames, providing essential support for scene understanding, navigation, and embodied interaction.  Despite significant advances in visual understanding, visual spatial reasoning remains a fundamental challenge for current VLMs~\cite{ray2024sat,yang2025vsibench,wang2026mindcube}.

\begin{figure}[t]
    \centering
    \includegraphics[width=\columnwidth]{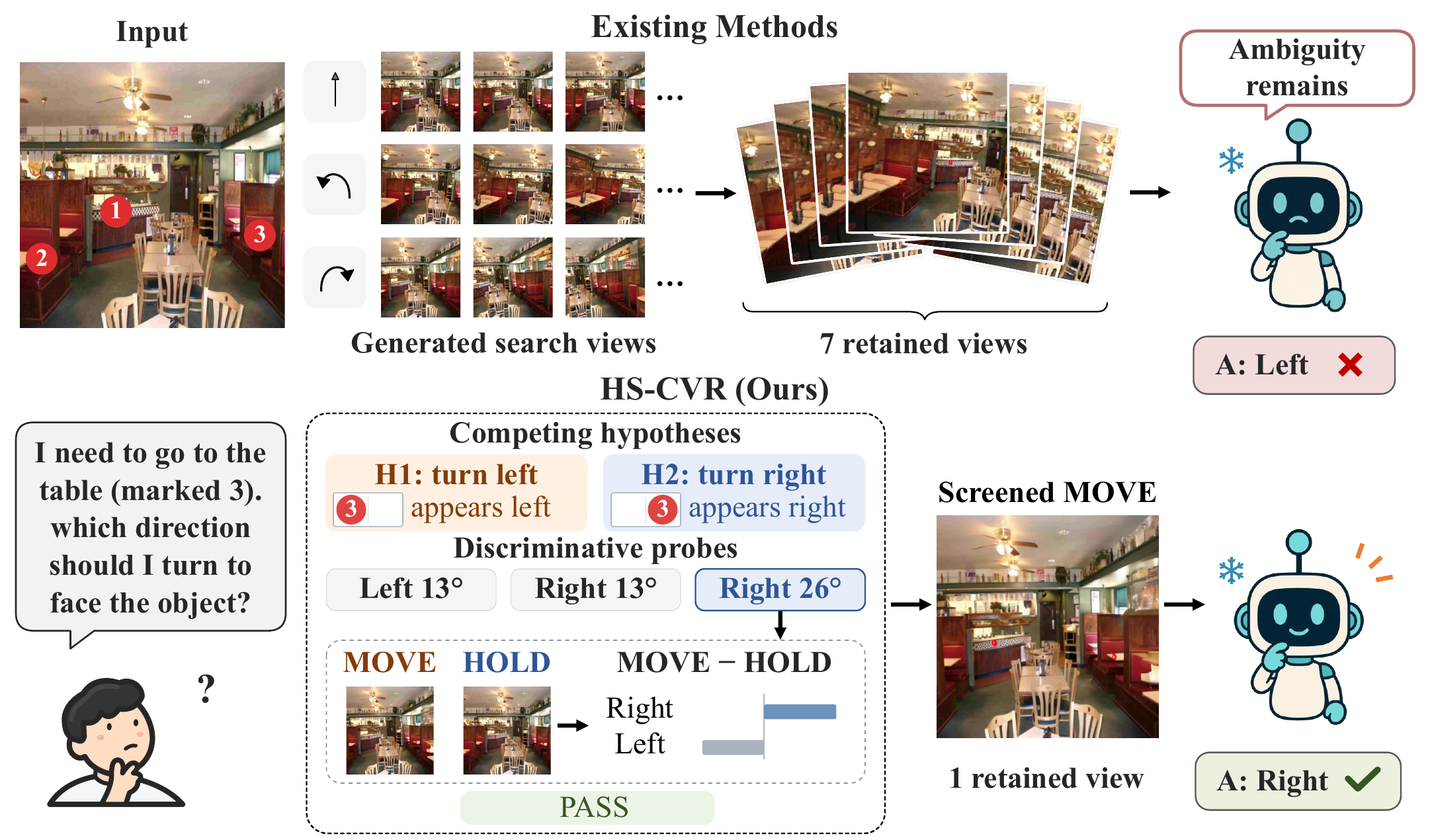}
    \caption{\textbf{Motivation of HS-CVR.} Existing methods typically explore novel viewpoints and rely on VLM-based scoring to select generated views, but may retain misleading observations that lead to incorrect spatial reasoning. HS-CVR explicitly considers competing spatial hypotheses and evaluates camera observations through matched MOVE/HOLD comparisons, thereby constructing a more reliable visual context for spatial reasoning.}
    \label{fig:motivation}
\end{figure}

With recent advances in generative world models, camera-controlled view synthesis has emerged as a promising approach to enhancing visual spatial reasoning at test time~\cite{zhou2025seva}. Viewpoint-augmentation methods, such as MindJourney~\cite{yang2025mindjourney} and ReRe~\cite{ma2026rere}, expand visual observations through camera exploration or synthesized complementary views. However, additional viewpoints may reveal new scene content without effectively distinguishing alternative spatial interpretations. Other approaches focus on adaptive imagination and evidence verification. AVIC~\cite{yu2026avic} controls when and how extensively visual imagination is performed, while ViSA~\cite{jha2025visa} evaluates generated trajectories through frame-anchored spatial assertions. Nevertheless, these strategies do not explicitly assess how individual camera interventions contribute to specific spatial relations within the existing visual context.

A further challenge lies in determining how generated observations should contribute to spatial reasoning. Although novel viewpoints can reveal additional spatial information, they may also introduce redundant or misleading observations that interfere with subsequent reasoning~\cite{yu2026avic}. More importantly, the usefulness of a generated view depends on the existing visual context, as an observation that appears informative in isolation may provide little additional information when considered alongside other views. Effective utilization of generated observations therefore requires assessing their contributions to spatial reasoning.

In this paper, we propose \textbf{HS-CVR} (\textbf{H}ypothesis-guided \textbf{S}earch and \textbf{C}ounterfactual \textbf{V}iew \textbf{R}efinement), a test-time scaling framework that integrates hypothesis-guided visual exploration with counterfactual view refinement. Hypothesis-Guided Camera Search explicitly represents spatial entities, reference frames, and competing relations in a structured hypothesis state, guiding camera exploration toward viewpoints that distinguish alternative spatial interpretations. Feedback from generated observations further guides subsequent exploration. Counterfactual View Refinement evaluates generated observations through matched moving and stationary camera conditions, measuring their relative support for specific spatial relations within the existing visual context. This context-aware evaluation guides the replacement or supplementation of selected views, constructing a more informative visual context for final spatial reasoning. Both mechanisms operate with frozen models without additional training.

While existing benchmarks evaluate diverse spatial reasoning capabilities~\cite{ray2024sat,yang2025vsibench,wang2026mindcube}, the joint evaluation of cross-view landmark correspondence, reference-frame transformations, and compositional spatial reasoning in real scenes remains underexplored. To address this gap, we introduce \textbf{RefS-Bench}, a geometry-grounded benchmark designed to evaluate compositional spatial reasoning across real-world viewpoint changes. Extensive experiments on SAT-Real and RefS-Bench demonstrate that HS-CVR outperforms existing world-model-assisted approaches while retaining substantially fewer generated views for final question answering. Evaluations across different VLM backbones further demonstrate its effectiveness, while fixed-budget comparisons show competitive inference latency. In summary, our main contributions are as follows:
\begin{itemize}
    \item We propose HS-CVR, a test-time scaling framework that guides camera exploration through competing spatial hypotheses and refines generated views through counterfactual comparisons.

    \item We introduce RefS-Bench, a geometry-grounded benchmark for evaluating compositional spatial reasoning across real-world viewpoints.

    \item Extensive experiments on SAT-Real and RefS-Bench demonstrate improvements across VLM backbones, with substantially fewer retained views and competitive inference latency under a fixed generation budget.
\end{itemize}

\section{Related Work}
\label{sec:related}

\noindent\textbf{Spatial Reasoning in Vision-Language Models.}
Vision-language models (VLMs) have made significant progress in visual understanding through multimodal training~\cite{liu2023llava,liu2024llava15,zhu2025internvl3}, yet spatial reasoning across viewpoints and reference frames remains challenging. SpatialVLM~\cite{chen2024spatialvlm}, SpatialRGPT~\cite{cheng2024spatialrgpt}, and SpatialBot~\cite{cai2025spatialbot} improve spatial understanding through geometric supervision and spatial grounding. Meanwhile, benchmarks such as VSR~\cite{liu2023vsr}, BLINK~\cite{fu2024blink}, and SAT~\cite{ray2024sat} evaluate visual and spatial reasoning capabilities. VSI-Bench~\cite{yang2025vsibench}, MMSI-Bench~\cite{yang2026mmsi}, MindCube~\cite{wang2026mindcube}, and STARE~\cite{li2026stare} further investigate spatial understanding and visual simulation. More closely related to reference-frame reasoning, ViewSpatial-Bench~\cite{li2025viewspatial} and SCOPE~\cite{kim2026scope} examine spatial localization and consistency across perspectives. Our RefS-Bench complements these benchmarks by combining cross-view landmark correspondence with compositional reference-frame transformations under geometrically verifiable supervision.
\par\noindent
\textbf{World Models and Test-Time Visual Exploration.}
Advances in scene reconstruction~\cite{mildenhall2020nerf,kerbl2023gaussian}, geometric estimation~\cite{wang2024dust3r,wang2025vggt}, and camera-controllable generation~\cite{wang2024motionctrl,he2024cameractrl,zheng2024cami2v,zhou2025seva} have enabled visual exploration beyond observed viewpoints. Related methods further extend novel-view synthesis and trajectory control~\cite{yu2024wonderjourney,yu2025viewcrafter,yu2025trajectorycrafter}. Building on these capabilities, MindJourney~\cite{yang2025mindjourney} introduces VLM-guided spatial beam search to acquire helpful observations, while AVIC~\cite{yu2026avic} adaptively controls when and how much visual imagination is performed. ReRe~\cite{ma2026rere} revisits spatial judgments through complementary synthesized views, and SandboxVLM~\cite{liu2026sandboxvlm} constructs abstract 3D representations from multi-view priors. These approaches demonstrate different ways to incorporate generated spatial information into reasoning. Our method focuses on hypothesis-discriminative exploration, selecting camera actions according to the predicted observational differences between competing spatial interpretations.
\par\noindent
\textbf{Test-Time Visual Evidence Evaluation.}
Test-time visual reasoning methods, including V*~\cite{wu2024vstar}, Visual Sketchpad~\cite{hu2024visualsketchpad}, and Visual CoT~\cite{shao2024visualcot}, improve reasoning through intermediate visual operations. Related approaches investigate visual evidence reliability through contrastive decoding and hallucination correction~\cite{leng2024vcd,huang2024opera,yin2024woodpecker}. More closely related to world-model-assisted reasoning, ViSA~\cite{jha2025visa} introduces frame-anchored spatial assertions to verify generated trajectories. Our method instead evaluates the relation-specific support of generated observations through matched moving and stationary camera conditions. By incorporating this counterfactual comparison into evidence refinement, it constructs a visual context that better supports the spatial relations required for final reasoning.

\section{Method}
\label{sec:method}

\begin{figure*}[t]
    \centering
    \includegraphics[width=\textwidth]{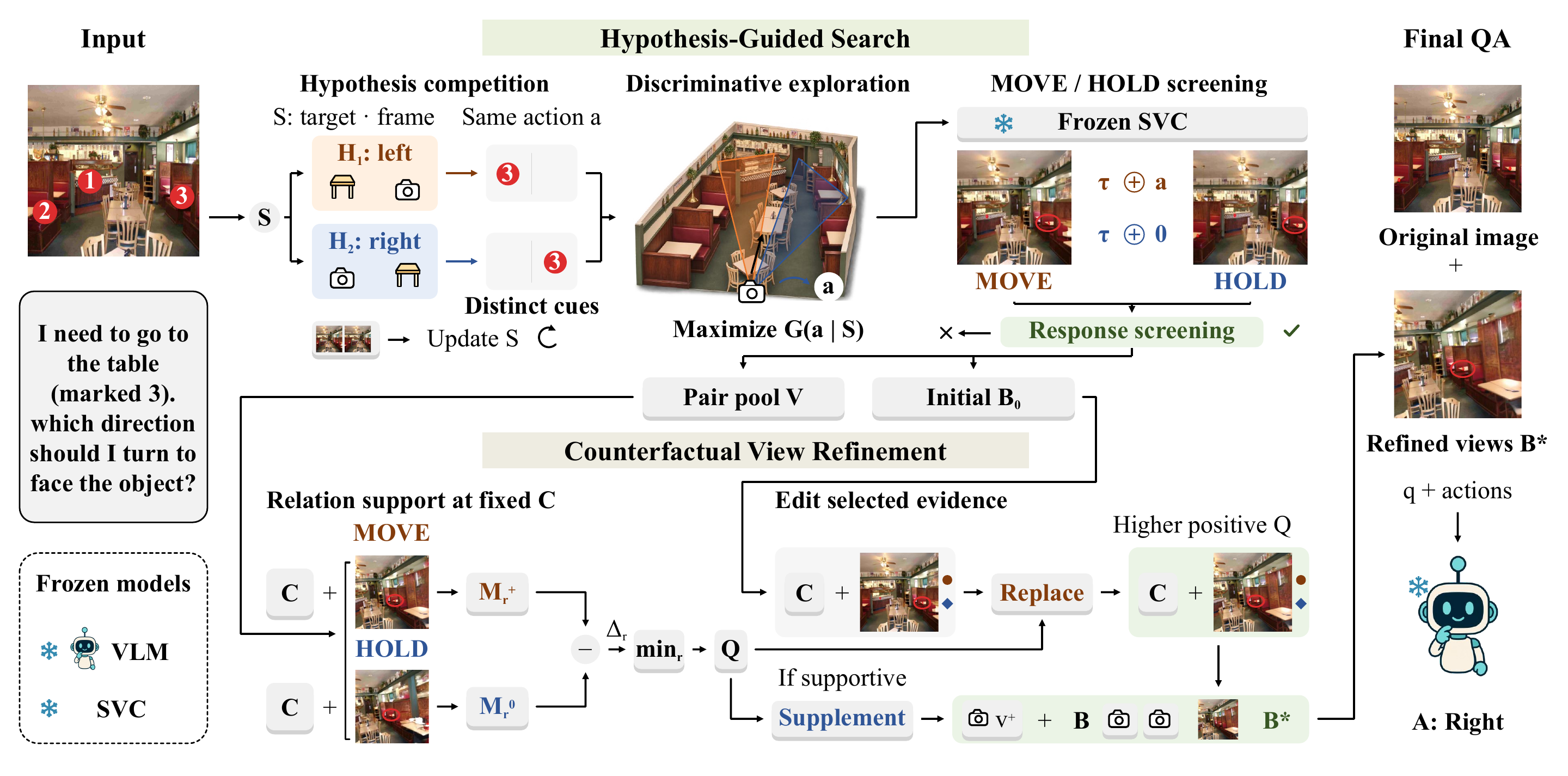}
    \caption{\textbf{Overall architecture of HS-CVR.} Hypothesis-Guided Camera Search selects discriminative camera actions based on competing spatial hypotheses and screens generated observations through matched MOVE/HOLD comparisons. Counterfactual View Refinement evaluates their relation-specific support within the existing visual context, replacing or supplementing selected views to construct a refined visual context for final question answering.}
    \label{fig:method}
\end{figure*}

\subsection{Overall Architecture}
\label{sec:overview}

Given observed RGB images $\mathcal I$, a spatial question $q$, and answer choices $\mathcal A$, HS-CVR acquires and evaluates additional observations through a frozen vision-language model $F_\theta$ and a frozen camera-controllable world model $W_\phi$. As shown in \cref{fig:method}, the framework comprises two stages. \emph{Hypothesis-Guided Camera Search} uses competing spatial interpretations to direct camera exploration and collect paired observations. \emph{Counterfactual View Refinement} evaluates their relation-specific support and constructs the evidence retained for answering.

Search maintains a hypothesis state $\mathcal S$ and a pool $\mathcal V$ of MOVE/HOLD observation pairs. Compatible moving-camera views form an initial evidence sequence $\mathcal B_0$, which is refined into $\mathcal B^\star$. The frozen VLM then generates the final answer using the original inputs, refined views, and their corresponding camera-action descriptions.

\subsection{Hypothesis-Guided Camera Search}
\label{sec:hypothesis_search}

Conventional world-model exploration typically prioritizes viewpoints using general exploration or helpfulness scores, which may favor newly revealed scene content without resolving the spatial ambiguity underlying a question. We instead guide camera search by explicitly considering competing spatial hypotheses and selecting actions whose predicted observations can distinguish between them.

\noindent\textbf{Typed spatial hypotheses.} We decompose each question into typed spatial relations:
\begin{equation}
    r=(e_r^{\mathrm{tar}},e_r^{\mathrm{ref}},f_r,\xi_r,\mathcal H_r),
    \label{eq:typed_relation}
\end{equation}
where $e_r^{\mathrm{tar}}$ and $e_r^{\mathrm{ref}}$ denote the target and reference entities, $f_r$ specifies the reference frame, $\xi_r$ represents the queried spatial or temporal state, and $\mathcal H_r=\{h_{r,1},\ldots,h_{r,K_r}\}$ contains $K_r$ competing spatial hypotheses. The VLM grounds these relations in the original observations and maintains a shared hypothesis state $\mathcal S$ comprising active, provisional, and conflicting spatial claims. Each search node retains its camera trajectory and observation feedback.

\noindent\textbf{Hypothesis-discriminative action planning.} For a proposed camera program $a$, VLM predicts an observation signature $\sigma_{r,h}(a)$ under each $h\in\mathcal H_r$. We prioritize actions:
\begin{equation}
\begin{aligned}
G(a\mid\mathcal S)=\sum_{r\in\mathcal R_{\mathrm{act}}}\Bigg(
|\mathcal H_r|-\max_s\sum_{h\in\mathcal H_r}
\mathbf 1[\sigma_{r,h}(a)=s]\Bigg),
\end{aligned}
\label{eq:action_discrimination}
\end{equation}
where $\mathcal R_{\mathrm{act}}$ denotes the active relations. The signatures partition competing hypotheses by their predicted observable outcomes, and $G$ favors actions that reduce the largest indistinguishable group. Candidate camera programs combine world-up rotations and camera-relative horizontal translations, explored through a budgeted best-first frontier. Observation feedback updates $\mathcal S$ and guides subsequent action proposals.

\noindent\textbf{Matched camera experiments.} Predicted discriminability guides where to look, and paired generation measures the response to the actual camera extension. For trajectory prefix $\tau$ and candidate action $a$, we generate
\begin{equation}
\begin{aligned}
\mathbf V^+ &= W_\phi(I_{\mathrm{ref}},\tau\oplus a;z),\\
\mathbf V^0 &= W_\phi(I_{\mathrm{ref}},\tau\oplus 0_a;z),
\end{aligned}
\label{eq:paired_trajectories}
\end{equation}
where MOVE executes $a$, while HOLD keeps the camera stationary over the same extension after the identical prefix. Both share seed $z$, generation settings, and matched frame positions. This pairing isolates the effects of camera motion from generation variability. Let $v=(v^+,v^0)$ be a sampled observation pair, and let $s_j(v)$ be the frozen VLM's full-text log-likelihood of answer choice $a_j$ given the original input and $v$. We measure the paired answer response by
\begin{equation}
\begin{aligned}
d_j(v)&=s_j(v^+)-s_j(v^0),\\
\rho(v)&=\max_j d_j(v)-\min_j d_j(v).
\end{aligned}
\label{eq:paired_response}
\end{equation}
The spread $\rho(v)$ measures how differently the camera intervention affects competing answer choices. A pair enters $\mathcal V$ when the target is observable, its spatial claims are reference-frame grounded, and $\rho(v)>\delta_\rho$, where $\delta_\rho$ is a predefined threshold. Observation feedback updates the search frontier, while claim-compatible MOVE views initialize $\mathcal B_0$.

\subsection{Counterfactual View Refinement}
\label{sec:counterfactual_refinement}

An observation admitted during search may still be redundant or provide weak support once combined with other selected views. We therefore evaluate candidates through matched MOVE/HOLD comparisons, measuring their support for specific spatial relations relative to competing interpretations within the existing visual context.

\noindent\textbf{Counterfactual relational evidence scoring.}
Each candidate pair $v=(v^+,v^0)$ is associated with spatial claims $\mathcal R(v)$. For each relation $r$, let $h_r\in\mathcal H_r$ denote a provisional anchor obtained from the initial evidence or a uniquely claimed relation. Candidates inconsistent with these anchors are excluded. The anchors guide evidence selection, while final QA jointly reasons over the original observations and refined views to determine the spatial answer.

Given the other selected views $C$ and an observation $u\in\{v^+,v^0\}$, we compute the full-text conditional log-likelihood of a relation hypothesis $h$:
\begin{equation}
\ell_r(h\mid C,u)=\sum_{k=1}^{|h|}
\log p_\theta(h_k\mid\mathcal I,q,r,C,u,h_{<k}).
\label{eq:hypothesis_likelihood}
\end{equation}
We measure its support relative to competing hypotheses as
\begin{equation}
\begin{aligned}
M_r(C,u)={}&\ell_r(h_r\mid C,u)\\
&-\log\!\sum_{h\in\mathcal H_r\setminus\{h_r\}}
\exp\!\bigl(\ell_r(h\mid C,u)\bigr).
\end{aligned}
\label{eq:relative_hypothesis_support}
\end{equation}
Comparing MOVE and HOLD under the same visual context yields the counterfactual support difference:
\begin{equation}
\Delta_r(v\mid C)=M_r(C,v^+)-M_r(C,v^0).
\label{eq:counterfactual_margin}
\end{equation}
For observations associated with multiple spatial relations, we define the overall evidence score as
\begin{equation}
Q(v\mid C)=\min_{r\in\mathcal R(v)}\Delta_r(v\mid C).
\label{eq:contextual_view_score}
\end{equation}
This criterion combines competing hypothesis support, matched camera comparisons, and contextual evaluation. Taking the minimum prevents strong support for one relation from masking weaker support for another. While search uses the answer-level response $\rho$ to assess camera experiments, refinement uses the relation-level score $Q$ to evaluate generated observations.

\noindent\textbf{Evidence-set refinement.}
The score $Q$ guides the replacement and supplementation of selected views. Each retained MOVE view remains associated with its matched HOLD observation for scoring. For an incumbent view $o$, let $C_o=\mathcal B\setminus\{o\}$. Compatible candidates are shortlisted using $Q(v\mid\varnothing)$ and re-evaluated under the fixed context $C_o$. The highest-scoring candidate $v^\star$ replaces $o$ if
\begin{equation}
Q(v^\star\mid C_o)>
\max\!\left\{Q(o\mid C_o),0\right\}+\varepsilon.
\label{eq:replacement_acceptance}
\end{equation}
After replacement, additional candidates are evaluated against the updated evidence set $\mathcal B$. A candidate $v_{\mathrm{add}}$ is admitted if
\begin{equation}
Q(v_{\mathrm{add}}\mid\mathcal B)>\varepsilon.
\label{eq:supplement_acceptance}
\end{equation}
Replacement compares the incumbent and challenger under the same remaining context $C_o$, while supplementation evaluates new candidates against the full retained set $\mathcal B$. This allows refinement to account for how each observation complements the existing visual context, rather than treating view quality as an isolated property. The resulting MOVE views and their corresponding camera-action descriptions form $\mathcal B^\star$.

\noindent\textbf{Inference budget.}
Search uses a maximum depth of four, up to six MOVE/HOLD experiments, 192 generated frames, and 180 VLM calls. Camera programs contain at most six atomic actions. The complete procedure is summarized in \cref{alg:hscvr}.

\begin{algorithm}[t]
\caption{HS-CVR: hypothesis-guided exploration and evidence refinement}
\label{alg:hscvr}
\begin{algorithmic}[1]
\Require Original images $\mathcal I$, question $q$, choices $\mathcal A$, frozen $F_\theta,W_\phi$
\Ensure Final answer $\hat y$
\State Initialize spatial state $\mathcal S$, frontier $\mathcal F$, and pool $\mathcal V\gets\varnothing$
\While{$\mathcal F\neq\varnothing$ and search budget remains}
    \State Propose camera extensions and prioritize by $G(a\mid\mathcal S)$
    \State Generate matched MOVE/HOLD pairs $v=(v^+,v^0)$
    \State Evaluate $\rho(v)$ and reference-frame grounding
    \State Update $\mathcal S,\mathcal F$, and add admissible pairs to $\mathcal V$
\EndWhile
\State $\mathcal B\gets\textsc{SelectCompatible}(\mathcal V)$ and fix provisional relation anchors
\For{each incumbent $o\in\mathcal B$}
    \State $C_o\gets\mathcal B\setminus\{o\}$
    \State Shortlist compatible candidates by $Q(v\mid\varnothing)$
    \If{the shortlist is nonempty}
        \State $v^\star\gets\arg\max_v Q(v\mid C_o)$ over the shortlist
        \If{$v^\star$ satisfies \cref{eq:replacement_acceptance}}
            \State $\mathcal B\gets\textsc{ReplaceSlot}(\mathcal B,o,v^\star)$
        \EndIf
    \EndIf
\EndFor
\State Shortlist additional candidates and evaluate $Q(v\mid\mathcal B)$
\If{an admissible candidate satisfies \cref{eq:supplement_acceptance}}
    \State Add the highest-scoring candidate to $\mathcal B$
\EndIf
\State Sort $\mathcal B$ by acquisition order to obtain $\mathcal B^\star$
\State \Return $\operatorname{Parse}[\operatorname{Generate}_\theta(\mathcal I,q,\mathcal A,\mathcal B^\star)]$
\end{algorithmic}
\end{algorithm}

\section{RefS-Bench}
\label{sec:benchmark}

Existing benchmarks, including SAT-Real~\cite{ray2024sat}, VSI-Bench~\cite{yang2025vsibench}, MindCube~\cite{wang2026mindcube}, and ViewSpatial-Bench~\cite{li2025viewspatial}, evaluate diverse spatial reasoning capabilities. However, the contribution of additional generated viewpoints to compositional spatial reasoning across real observations remains less directly examined. To address this gap, we introduce \textbf{RefS-Bench} (\textbf{Ref}erence-aware \textbf{S}patial Reasoning Benchmark), comprising 3,000 geometrically grounded questions from 1,183 ARKitScenes~\cite{baruch2021arkitscenes} RGB-D capture groups, with an emphasis on cross-view landmark correspondence and reference-frame transformations.

\begin{figure*}[t]
    \centering
    \includegraphics[width=\textwidth]{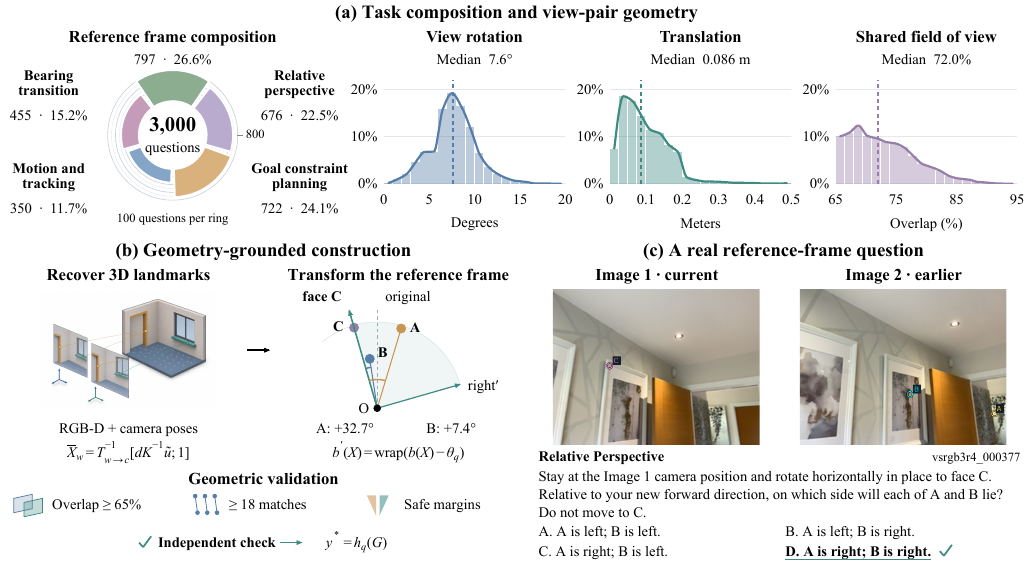}
    \caption{\textbf{Overview of RefS-Bench.}
    (a) Task distribution and geometric statistics of real viewpoint pairs.
    (b) Geometry-grounded construction through 3D landmark recovery, reference-frame transformation, and answer verification.
    (c) A real cross-view question requiring landmark correspondence and reasoning under a hypothetical heading.}
    \label{fig:refs_example}
\end{figure*}

\subsection{Compositional Cross-View Tasks}
\label{sec:refs_design}

Each question presents two overlapping real RGB views of the same scene, captured from current and earlier viewpoints. Stationary landmarks are marked with letters, sometimes in only one view. Answering requires establishing cross-view correspondence and reasoning about spatial relationships under changing reference frames.

As shown in \cref{fig:refs_example}(a), RefS-Bench covers five task families:
\textbf{Bearing Transition (BT)} evaluates changes in landmark bearing, and
\textbf{Motion and Tracking (MT)} combines observer motion with landmark tracking, and
\textbf{Relative Perspective (RP)} reasons under hypothetical headings, and
\textbf{Goal Constraint Planning (GP)} requires satisfying multiple directional constraints, and
\textbf{Reference-Frame Composition (RC)} combines relations across reference frames.
For example, \cref{fig:refs_example}(c) requires locating landmarks A and B across observations and determining their relative directions after hypothetically turning toward C.

\subsection{Geometry-Grounded Construction}
\label{sec:refs_construction}

We construct questions from real RGB-D observations and recorded camera poses, as shown in \cref{fig:refs_example}(b). View pairs are selected using depth-consistent correspondence, requiring at least 65\% bidirectional overlap and 18 geometrically verified feature matches. Relative rotation and translation are bounded by $20^\circ$ and $0.5$\,m. Landmarks are further filtered for correspondence reliability, visibility, and sufficient angular margins. These constraints preserve reliable cross-view correspondence while retaining viewpoint changes that require reference-frame reasoning.

To derive geometric answers, we express spatial directions in the reference frame specified by the question rather than relying on image-plane positions. For a landmark $X$ and observer position $C$, its horizontal bearing in a reference frame is
\begin{equation}
    b(X;C)=\operatorname{atan2}\!\left(
    \mathbf e_{\mathrm{right}}^\top(X-C),
    \mathbf e_{\mathrm{forward}}^\top(X-C)
    \right),
    \label{eq:benchmark_bearing}
\end{equation}
where $\mathbf e_{\mathrm{right}}$ and $\mathbf e_{\mathrm{forward}}$ define the reference-frame axes. An in-place heading change rotates these axes while keeping $C$ fixed, whereas a viewpoint change also updates the observer position. The landmark can have different bearings across reference frames despite its unchanged 3D position. Spatial relations and reference answers are derived from geometric transformations and independently verified. Since the reference answers are independent of generated observations and model predictions, the benchmark evaluates spatial reasoning against fixed geometric ground truth.

Evaluated models receive only the two RGB views, landmark markers, questions, and answer choices, and depth and camera poses are reserved for benchmark construction. Images are resized to $512\times512$ with aspect-preserving padding. BT uses three choices, while the other families use four. Each capture group contributes at most eight questions and two per family. We report overall and category-wise macro accuracy, with paired comparisons across methods.

\section{Experiments}
\label{sec:experiments}

\providecommand{\hscvrMuted}[1]{\textcolor[gray]{0.48}{#1}}

\subsection{Experimental Setup}
\label{sec:exp_setup}

We evaluate HS-CVR on SAT-Real~\cite{ray2024sat} and RefS-Bench using InternVL3-14B~\cite{zhu2025internvl3} and Qwen3.5-27B~\cite{qwen3.5} backbones with Stable Virtual Camera (SVC)~\cite{zhou2025seva}. We additionally benchmark multiple large frontier models, GPT 6 Sol, Claude Opus 5.5, Gemini 4 Argon, and DeepSeek V4.1 Flash, on RefS-Bench under a direct-QA setting without generated views. SVC uses 20 diffusion steps, classifier-free guidance of 4, seed 23, and 16 decoded frames at short-side resolution 576. InternVL3-14B runs in BF16, and final QA uses greedy decoding with up to 1,024 new tokens. All input images are resized to $512\times512$.

SAT-Real contains 150 questions across five categories. We follow the evaluation pipeline of AVIC~\cite{yu2026avic}. We report accuracy, paired answer changes, and generated-image slots retained for final QA. Input-control experiments use a fixed HS-CVR final-QA template and vary the provided visual and action evidence.

\subsection{Main Results}
\label{sec:main_results}

\begingroup

\def\HSCVRmuted#1{\textcolor{black!45}{#1}}
\def\HSCVRscore#1#2{%
  \cellcolor{black!\number\numexpr 2*#1\relax}#2}

\def\HSCVRours#1{\cellcolor{black!7}#1}

\def\HSCVRgroup#1#2{%
  \rowcolor{black!6}%
  \multicolumn{#1}{l}{\rule{0pt}{2.45ex}\textit{#2}}\\}
\def\HSCVRbadge{%
  {\setlength{\fboxsep}{1.25pt}\setlength{\fboxrule}{0.3pt}%
   \fcolorbox{black!32}{black!2}{%
     \fontsize{6}{6.6}\selectfont
     \sffamily\bfseries\color{black!55}RL}}}

\begin{table*}[t]
\centering

\caption{\textbf{Main results on SAT-Real and RefS-Bench.}
Accuracies are reported in \% and grouped by QA backbone. Bold and underlined values indicate the best and second-best scores within each group, with ties sharing rank. Frontier models are evaluated under direct QA without rank highlighting. The muted AVIC-R row is reference-only, as it employs RL. For RefS-Bench, Overall Acc. and Avg. denote micro and macro accuracy, respectively. Slots and Views/QA count total and average generated-image inputs retained for final QA.}
\label{tab:main_results}
\label{tab:sat_results}
\label{tab:refs_results}

\small
\setlength{\tabcolsep}{3pt}
\renewcommand{\arraystretch}{1.13}
\arrayrulecolor{black!42}

\begin{tabularx}{\textwidth}{
  ll*{6}{>{\centering\arraybackslash}X}cc
}
\toprule[0.8pt]

\multicolumn{10}{c}{
  \rule{0pt}{2.7ex}
  \textbf{(a) SAT-Real}
}\\

\addlinespace[3pt]

\textbf{Method} &
\textbf{Policy model} &
\textbf{\textit{EgoM}} &
\textbf{\textit{ObjM}} &
\textbf{\textit{EgoAct}} &
\textbf{\textit{Goal}} &
\textbf{\textit{Pers}} &
\textbf{\textit{Avg.}} &
\textbf{\textit{Slots}} &
\textbf{\textit{Views/QA}} \\

\cmidrule(r){1-1}
\cmidrule(r){2-2}
\cmidrule(r){3-7}
\cmidrule(r){8-8}
\cmidrule(l){9-10}
\addlinespace[1pt]

\HSCVRgroup{10}{QA backbone: InternVL3-14B}
\addlinespace[2pt]

Direct QA & - &
\HSCVRscore{1}{56.5} &
\HSCVRscore{5}{\underline{69.6}} &
\HSCVRscore{1}{54.1} &
\HSCVRscore{1}{73.5} &
\HSCVRscore{4}{\underline{45.5}} &
\HSCVRscore{1}{59.3} &
- & - \\

+ MindJourney & - &
\HSCVRscore{3}{69.6} &
\HSCVRscore{4}{60.9} &
\HSCVRscore{6}{\textbf{78.4}} &
\HSCVRscore{4}{\underline{79.4}} &
\HSCVRscore{1}{42.4} &
\HSCVRscore{4}{66.7} &
1,279 & 8.527 \\

+ AVIC & InternVL3-14B &
\HSCVRscore{6}{\textbf{95.7}} &
\HSCVRscore{6}{\textbf{73.9}} &
\HSCVRscore{3}{62.2} &
\HSCVRscore{2}{76.5} &
\HSCVRscore{1}{42.4} &
\HSCVRscore{5}{\underline{68.0}} &
223 & 1.487 \\

+ AVIC & Qwen2.5-VL-7B &
\HSCVRscore{3}{73.9} &
\HSCVRscore{1}{47.8} &
\HSCVRscore{4}{\underline{67.6}} &
\HSCVRscore{1}{73.5} &
\HSCVRscore{1}{42.4} &
\HSCVRscore{2}{61.3} &
- & - \\

\HSCVRmuted{+ AVIC-R}\,\HSCVRbadge &
\HSCVRmuted{Qwen2.5-VL-7B} &
\HSCVRmuted{82.6} &
\HSCVRmuted{52.2} &
\HSCVRmuted{70.3} &
\HSCVRmuted{85.3} &
\HSCVRmuted{54.5} &
\HSCVRmuted{69.3} &
\HSCVRmuted{-} &
\HSCVRmuted{-} \\

\addlinespace[1.4pt]

\rowcolor{black!1}
\HSCVRours{\textbf{+ HS-CVR (Ours)}} &
InternVL3-14B &
\HSCVRscore{4}{\underline{78.3}} &
\HSCVRscore{4}{65.2} &
\HSCVRscore{6}{\textbf{78.4}} &
\HSCVRscore{6}{\textbf{85.3}} &
\HSCVRscore{6}{\textbf{48.5}} &
\HSCVRscore{6}{\textbf{71.3}} &
151 & 1.007 \\

\addlinespace[5pt]

\HSCVRgroup{10}{QA backbone: Qwen3.5-27B}
\addlinespace[2pt]

Direct QA & - &
\HSCVRscore{3}{\textbf{100.0}} &
\HSCVRscore{3}{\underline{69.6}} &
\HSCVRscore{1}{70.3} &
\HSCVRscore{4}{\underline{85.3}} &
\HSCVRscore{6}{\textbf{69.7}} &
\HSCVRscore{2}{78.0} &
- & - \\

+ MindJourney & - &
\HSCVRscore{3}{\textbf{100.0}} &
\HSCVRscore{3}{\underline{69.6}} &
\HSCVRscore{6}{\textbf{89.2}} &
\HSCVRscore{1}{79.4} &
\HSCVRscore{1}{\underline{66.7}} &
\HSCVRscore{4}{\underline{80.7}} &
3,282 & 21.880 \\

+ AVIC & Qwen3.5-27B &
\HSCVRscore{3}{\textbf{100.0}} &
\HSCVRscore{1}{65.2} &
\HSCVRscore{1}{70.3} &
\HSCVRscore{4}{\underline{85.3}} &
\HSCVRscore{1}{\underline{66.7}} &
\HSCVRscore{1}{76.7} &
51 & 0.340 \\

\addlinespace[1.4pt]

\rowcolor{black!1}
\HSCVRours{\textbf{+ HS-CVR (Ours)}} &
Qwen3.5-27B &
\HSCVRscore{3}{\textbf{100.0}} &
\HSCVRscore{6}{\textbf{78.3}} &
\HSCVRscore{5}{\underline{86.5}} &
\HSCVRscore{6}{\textbf{91.2}} &
\HSCVRscore{1}{\underline{66.7}} &
\HSCVRscore{6}{\textbf{84.0}} &
183 & 1.220 \\

\addlinespace[5pt]
\end{tabularx}

\par\nobreak\vspace{0pt}

\begin{tabularx}{\textwidth}{
  l
  *{5}{>{\centering\arraybackslash}X}
  >{\centering\arraybackslash}p{1.55cm}
  >{\centering\arraybackslash}X
  cc
}

\midrule[0.55pt]

\multicolumn{10}{c}{
  \rule{0pt}{2.7ex}
  \textbf{(b) RefS-Bench}
}\\

\addlinespace[3pt]

\textbf{Method} &
\textbf{\textit{BT}} &
\textbf{\textit{MT}} &
\textbf{\textit{RP}} &
\textbf{\textit{GP}} &
\textbf{\textit{RC}} &
\textbf{\textit{\mbox{Overall Acc.}}} &
\textbf{\textit{Avg.}} &
\textbf{\textit{Slots}} &
\textbf{\textit{Views/QA}} \\

\cmidrule(r){1-1}
\cmidrule(r){2-6}
\cmidrule(r){7-8}
\cmidrule(l){9-10}
\addlinespace[1pt]

\HSCVRgroup{10}{Large frontier (Direct QA)}
\addlinespace[2pt]

GPT 6 Sol &
63.52 & 44.00 & 79.73 & 36.43 & 74.28 &
61.23 & 59.59 & - & - \\

Claude Opus 5.5 &
38.02 & 25.71 & 68.49 & 79.36 & 21.46 &
49.00 & 46.61 & - & - \\

Gemini 4 Argon &
56.48 & 36.29 & 54.73 & 45.71 & 20.45 &
41.57 & 42.73 & - & - \\

DeepSeek V4.1 Flash &
41.32 & 26.57 & 49.41 & 37.67 & 37.64 &
39.57 & 38.52 & - & - \\

\addlinespace[5pt]

\HSCVRgroup{10}{QA backbone: InternVL3-14B}
\addlinespace[2pt]

Direct QA &
\HSCVRscore{6}{\textbf{36.04}} &
\HSCVRscore{1}{25.14} &
\HSCVRscore{1}{31.36} &
\HSCVRscore{1}{27.70} &
\HSCVRscore{1}{35.01} &
\HSCVRscore{1}{31.43} &
\HSCVRscore{1}{31.05} &
- & - \\

MindJourney &
\HSCVRscore{4}{\underline{34.51}} &
\HSCVRscore{3}{\underline{29.71}} &
\HSCVRscore{5}{\underline{42.75}} &
\HSCVRscore{2}{\underline{28.67}} &
\HSCVRscore{5}{\underline{56.71}} &
\HSCVRscore{5}{\underline{40.30}} &
\HSCVRscore{4}{\underline{38.47}} &
9,009 & 3.003 \\

AVIC &
\HSCVRscore{1}{32.09} &
\HSCVRscore{2}{28.57} &
\HSCVRscore{5}{41.12} &
\HSCVRscore{2}{28.25} &
\HSCVRscore{5}{55.33} &
\HSCVRscore{4}{38.97} &
\HSCVRscore{4}{37.07} &
5,923 & 1.974 \\

\addlinespace[1.4pt]

\rowcolor{black!1}
\HSCVRours{\textbf{HS-CVR (Ours)}} &
\HSCVRscore{6}{\textbf{36.04}} &
\HSCVRscore{6}{\textbf{38.57}} &
\HSCVRscore{6}{\textbf{44.08}} &
\HSCVRscore{6}{\textbf{32.96}} &
\HSCVRscore{6}{\textbf{60.23}} &
\HSCVRscore{6}{\textbf{43.83}} &
\HSCVRscore{6}{\textbf{42.38}} &
1,622 & 0.541 \\

\addlinespace[5pt]

\HSCVRgroup{10}{QA backbone: Qwen3.5-27B}
\addlinespace[2pt]

Direct QA &
\HSCVRscore{1}{56.04} &
\HSCVRscore{1}{67.14} &
\HSCVRscore{1}{82.10} &
\HSCVRscore{1}{52.77} &
\HSCVRscore{1}{83.44} &
\HSCVRscore{1}{69.70} &
\HSCVRscore{1}{68.30} &
- & - \\

MindJourney &
\HSCVRscore{3}{\underline{61.54}} &
\HSCVRscore{3}{\underline{72.86}} &
\HSCVRscore{6}{\textbf{91.72}} &
\HSCVRscore{3}{\underline{62.47}} &
\HSCVRscore{6}{\textbf{89.08}} &
\HSCVRscore{3}{\underline{77.20}} &
\HSCVRscore{3}{\underline{75.53}} &
51,633 & 17.211 \\

AVIC &
\HSCVRscore{1}{56.70} &
\HSCVRscore{1}{68.29} &
\HSCVRscore{1}{90.09} &
\HSCVRscore{1}{54.29} &
\HSCVRscore{1}{83.56} &
\HSCVRscore{1}{72.13} &
\HSCVRscore{1}{70.59} &
3,372 & 1.124 \\

\addlinespace[1.4pt]

\rowcolor{black!1}
\HSCVRours{\textbf{HS-CVR (Ours)}} &
\HSCVRscore{6}{\textbf{64.40}} &
\HSCVRscore{6}{\textbf{74.57}} &
\HSCVRscore{3}{\underline{90.53}} &
\HSCVRscore{6}{\textbf{64.40}} &
\HSCVRscore{3}{\underline{88.21}} &
\HSCVRscore{6}{\textbf{77.80}} &
\HSCVRscore{6}{\textbf{76.42}} &
3,823 & 1.274 \\

\bottomrule[0.8pt]

\end{tabularx}
\end{table*}

\endgroup

\noindent\textbf{SAT-Real.}
As shown in \cref{tab:main_results}(a), HS-CVR achieves 71.33\% accuracy with InternVL3-14B, outperforming both MindJourney and AVIC. With Qwen3.5-27B, our method further reaches 84.00\%, surpassing MindJourney and AVIC by 3.33 and 7.33 percentage points, respectively. Notably, HS-CVR retains only 183 generated-image slots for final QA, compared with 3,282 for MindJourney. These results highlight the effectiveness of targeted visual exploration and view refinement in improving spatial reasoning with substantially fewer retained observations.

\par\noindent
\textbf{RefS-Bench.}
On RefS-Bench, HS-CVR achieves 43.83\% accuracy with InternVL3-14B, improving over MindJourney and AVIC by 3.53 and 4.87 percentage points, respectively. Paired scene-cluster bootstrap analysis yields 95\% confidence intervals of $[1.95,5.09]$ and $[3.03,6.74]$ percentage points for these improvements, both excluding zero. With Qwen3.5-27B, HS-CVR achieves 77.80\% accuracy, compared with 69.70\% for Direct QA, 77.20\% for MindJourney, and 72.13\% for AVIC. Despite comparable accuracy to MindJourney, HS-CVR retains only 3,823 generated-image slots, compared with 51,633, reducing the final visual input by approximately 92.6\%. Both methods use generated views on approximately 2,300 questions, indicating that the difference primarily lies in the number of retained views rather than their coverage. Across the five task categories, HS-CVR improves over Direct QA in all categories, with the largest gain in Goal Constraint Planning (+11.63 points). It also leads MindJourney in bearing transition, motion and tracking, and goal-constrained planning, while MindJourney performs better in relative perspective and reference-frame composition.

We further evaluate four large frontier models under direct QA. GPT 6 Sol achieves the highest overall accuracy of 61.23\%, performing particularly well in Relative Perspective (79.73\%) and Reference-Frame Composition (74.28\%). In contrast, Claude Opus 5.5 achieves substantially higher accuracy in Goal Constraint Planning (79.36\%), despite its lower overall performance. These contrasting results reveal considerable variation in spatial reasoning capabilities across frontier models, highlighting the challenges of compositional spatial reasoning. Notably, HS-CVR with Qwen3.5-27B achieves 77.80\% accuracy, exceeding the strongest frontier direct-QA baseline by 16.57 percentage points.

\subsection{Ablation Studies}
\label{sec:ablation}

\begin{figure*}[t]
    \centering
    \includegraphics[width=\textwidth]{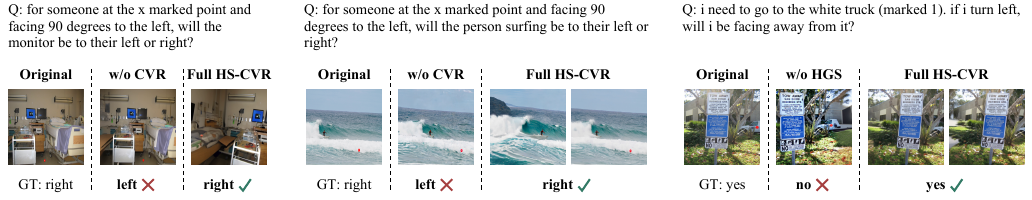}
    \caption{\textbf{Qualitative comparisons of HS-CVR.} Removing CVR leads to incorrect left/right judgments in the first two examples, while removing HGS results in an incorrect target-direction prediction in the third. Full HS-CVR answers all three correctly.}
    \label{fig:qualitative_ablation}
\end{figure*}

\begingroup

\def\HSCVRscore#1#2{%
  \cellcolor{black!\number\numexpr 2*#1\relax}#2}
\def\HSCVRours#1{\cellcolor{black!7}#1}

\begin{table*}[t]
\centering
\caption{\textbf{Core mechanism ablations with InternVL3-14B.}}
\label{tab:ablation}

\small
\setlength{\tabcolsep}{3pt}
\renewcommand{\arraystretch}{1.13}
\arrayrulecolor{black!42}

\begin{tabularx}{\textwidth}{
  l*{6}{>{\centering\arraybackslash}X}
}
\toprule[0.8pt]

& \multicolumn{3}{c}{
  \rule{0pt}{2.7ex}
  \textbf{SAT-Real}
}
& \multicolumn{3}{c}{
  \textbf{RefS-Bench}
} \\

\cmidrule(lr){2-4}
\cmidrule(l){5-7}
\addlinespace[3pt]

\textbf{Variant} &
\textbf{\textit{Correct}} &
\textbf{\textit{Acc. (\%)}} &
\textbf{\textit{$\Delta$}} &
\textbf{\textit{Correct}} &
\textbf{\textit{Acc. (\%)}} &
\textbf{\textit{$\Delta$}} \\

\cmidrule(r){1-1}
\cmidrule(r){2-4}
\cmidrule(l){5-7}
\addlinespace[2pt]

\rowcolor{black!1}
\HSCVRours{\textbf{Full HS-CVR}} &
\HSCVRscore{6}{\textbf{107}} &
\HSCVRscore{6}{\textbf{71.33}} &
\HSCVRours{-} &
\HSCVRscore{6}{\textbf{1,315}} &
\HSCVRscore{6}{\textbf{43.83}} &
\HSCVRours{-} \\

\addlinespace[2pt]
\midrule[0.45pt]
\addlinespace[2pt]

\textit{w/o.} Hypothesis-Guided Search &
\HSCVRscore{3}{95} &
\HSCVRscore{3}{63.33} &
\HSCVRscore{3}{$-8.00$} &
\HSCVRscore{3}{1,230} &
\HSCVRscore{3}{41.00} &
\HSCVRscore{3}{$-2.83$} \\

\textit{w/o.} MOVE/HOLD Contrast &
\HSCVRscore{3}{99} &
\HSCVRscore{3}{66.00} &
\HSCVRscore{3}{$-5.33$} &
\HSCVRscore{3}{1,233} &
\HSCVRscore{3}{41.10} &
\HSCVRscore{3}{$-2.73$} \\

\textit{w/o.} View Refinement &
\HSCVRscore{3}{103} &
\HSCVRscore{3}{68.67} &
\HSCVRscore{3}{$-2.67$} &
\HSCVRscore{3}{1,278} &
\HSCVRscore{3}{42.60} &
\HSCVRscore{3}{$-1.23$} \\

\bottomrule[0.8pt]
\end{tabularx}
\end{table*}

\endgroup

\noindent\textbf{Core mechanisms.}
As shown in \cref{tab:ablation}, removing any of the three mechanisms reduces accuracy on both benchmarks. HGS makes the largest contribution, with its removal decreasing performance by 8.00 and 2.83 percentage points on SAT-Real and RefS-Bench, respectively, highlighting the importance of directing exploration toward discriminative viewpoints. Removing MOVE/HOLD contrast or CVR degrades performance, demonstrating the complementary benefits of camera-based comparisons and context-aware evidence refinement. Disabling HOLD during search or refinement alone reduces SAT-Real accuracy to 66.67\% and 68.67\%, respectively, confirming its contribution at both stages. Removing CVR while retaining HGS reduces accuracy, indicating that evidence refinement provides benefits beyond discriminative exploration.

Provisional spatial anchors guide evidence selection but do not constrain the final answer. Among 16 SAT-Real questions with incorrect anchors directly aligned with the answer choices, CVR increases correct predictions from 6 to 8, illustrating that the final reasoning process can depart from initial spatial judgments.

\par\noindent
\textbf{Qualitative comparisons.}
As illustrated in \cref{fig:qualitative_ablation}, the first two examples highlight the role of CVR in refining observations for reference-frame judgments, while the third demonstrates how HGS changes the acquired viewpoints for target-direction reasoning. These cases illustrate the complementary roles of discriminative exploration and evidence refinement.

\subsection{Budget-Controlled Inference}
\label{sec:budget_controlled}

\begingroup

\def\HSCVRscore#1#2{%
  \cellcolor{black!\number\numexpr 2*#1\relax}#2}

\def\HSCVRours#1{%
  \multicolumn{1}{@{}l}{\cellcolor{black!7}#1}}

\begin{table}[t]
\centering
\caption{\textbf{Fixed-budget inference efficiency on SAT-Real.}
All methods use InternVL3-14B with at most two SVC trajectories per question. WM/Q denotes average executed trajectories, counting MOVE and HOLD separately. Time (s) reports average end-to-end inference latency per question on a single A800 GPU, excluding model loading. Slots counts generated-image inputs retained for final QA.}
\label{tab:budget2}

\small
\setlength{\tabcolsep}{3pt}
\renewcommand{\arraystretch}{1.13}
\arrayrulecolor{black!42}

\begin{tabularx}{\columnwidth}{
  @{}l*{4}{>{\centering\arraybackslash}X}@{}
}
\toprule[0.8pt]

\textbf{Method} &
\textbf{\textit{Acc. (\%)}} &
\textbf{\textit{WM/Q}} &
\textbf{\textit{Time (s)}} &
\textbf{\textit{Slots}} \\

\cmidrule(r){1-1}
\cmidrule(lr){2-4}
\cmidrule(l){5-5}
\addlinespace[1pt]

MindJourney &
\HSCVRscore{1}{62.67} &
\HSCVRscore{1}{2.00} &
\HSCVRscore{1}{111.56} &
\HSCVRscore{1}{506} \\

AVIC &
\HSCVRscore{3}{64.00} &
\HSCVRscore{6}{0.91} &
\HSCVRscore{6}{31.37} &
\HSCVRscore{3}{223} \\

\addlinespace[1.4pt]

\rowcolor{black!2}
\HSCVRours{\textbf{HS-CVR (Ours)}} &
\HSCVRscore{6}{\textbf{70.00}} &
\HSCVRscore{3}{1.75} &
\HSCVRscore{3}{63.30} &
\HSCVRscore{6}{62} \\

\bottomrule[0.8pt]
\end{tabularx}
\end{table}

\endgroup

Under the same two-trajectory budget, HS-CVR achieves 70.00\% accuracy, only 1.33 points below its full-budget performance (\cref{tab:budget2}). It outperforms MindJourney and AVIC by 7.33 and 6.00 points, respectively. Compared with MindJourney, HS-CVR reduces average inference latency by 43.26\% (63.30 vs. 111.56 s/question) while executing fewer SVC trajectories (1.75 vs. 2.00 per question), demonstrating higher accuracy with lower generation cost.

Notably, HS-CVR retains only 62 generated-image slots for final QA, compared with 506 for MindJourney and 223 for AVIC. Although AVIC achieves lower latency, HS-CVR delivers higher accuracy under the same budget. These results demonstrate that hypothesis-guided exploration and counterfactual view refinement enable effective test-time scaling, achieving a favorable accuracy--latency trade-off with a compact visual context for final reasoning.

\section{Conclusion}
\label{sec:conclusion}

In this paper, we proposed HS-CVR, a test-time scaling framework that integrates hypothesis-guided visual exploration with counterfactual view refinement. By explicitly considering competing spatial hypotheses and evaluating generated views through matched moving and stationary camera observations, HS-CVR improves how visual observations are acquired and utilized for spatial reasoning. We further introduced RefS-Bench to evaluate compositional spatial reasoning under real-world viewpoint changes. Extensive experiments on SAT-Real and RefS-Bench demonstrate improved performance across VLM backbones while retaining substantially fewer generated views for final question answering and maintaining competitive inference latency under a constrained generation budget. These findings highlight the importance of discriminative visual exploration and context-aware view refinement for effective world-model-assisted spatial reasoning.

{
    \small
    \bibliographystyle{ieeenat_fullname}
    \bibliography{main}
}

\clearpage

\appendix

\setcounter{figure}{0}
\setcounter{table}{0}
\setcounter{equation}{0}

\renewcommand{\thesection}{\Alph{section}}
\renewcommand{\thesubsection}{\thesection.\arabic{subsection}}
\renewcommand{\thefigure}{A\arabic{figure}}
\renewcommand{\thetable}{A\arabic{table}}
\renewcommand{\theequation}{A\arabic{equation}}

\renewcommand{\theHsection}{appendix.\Alph{section}}
\renewcommand{\theHsubsection}{\theHsection.\arabic{subsection}}
\renewcommand{\theHfigure}{appendix.\arabic{figure}}
\renewcommand{\theHtable}{appendix.\arabic{table}}
\renewcommand{\theHequation}{appendix.\arabic{equation}}

\twocolumn[
    \begin{center}
        \Large\bfseries Appendix
    \end{center}
    \vspace{0.5em}
]

\section{Implementation and Reproducibility}
\label{sec:supp-implementation}

The main paper defines Hypothesis-Guided Camera Search (HGS) and
Counterfactual View Refinement (CVR) in Eqs.~(1)--(10) and Algorithm~1.
Here we specify the frozen execution interfaces, camera-control conventions,
validation rules, and scoring protocol. \method{} updates neither the vision-language model (VLM)
nor the Stable Virtual Camera (SVC) world model. Unless noted otherwise,
the analyses use InternVL3-14B; Qwen3.5-27B is evaluated with the same
frozen procedure.

\subsection{Inference and Search Protocol}
\label{sec:supp-search-protocol}

SVC uses 20 diffusion steps, classifier-free guidance 4, seed 23, and
16 decoded frames per trajectory with short-side resolution 576. The VLM
receives images resized to $512\times512$; InternVL3-14B runs in BF16,
and final QA uses greedy decoding with at most 1,024 new tokens. Search
is bounded by depth four, six matched MOVE/HOLD experiments (12 individual
trajectory requests), 192 decoded frames, and 180 search-accounting VLM
units.

The initialization request uses the ordered real RGB images, question,
and answer choices. Its validated structured output contains
\texttt{objects}, \texttt{frames}, and \texttt{relations}. Object records
provide an ID, description, and zero-based input-image index; frames
specify camera, observer, object, world, or unknown references. Each
relation binds typed entities and reference frame, a queried state, and
two to four textual hypotheses. Invalid references and cyclic bindings
are rejected.

At each search step, the planner returns up to three proposals. Each
proposal gives multiple ordered camera primitives, targeted relation IDs,
a purpose, and an observable-outcome signature for every hypothesis in
hypothesis order. Signatures are grouped by exact string equality;
a plan with nonpositive discriminative gain or an already executed
normalized trajectory is ineligible. Frontier ordering favors fewer
previous expansions, more unresolved or conflicting relations, then
depth and deterministic node ID. Within a frontier node, proposals are
ranked by predicted discrimination and deterministic trajectory
tie-breakers.

\begin{table}[t]
\centering
\caption{Implementation overview of the main execution stages
and their key decision criteria.}
\label{tab:supp-contract}
\footnotesize
\setlength{\tabcolsep}{3pt}
\begin{tabularx}{\linewidth}{@{}lX@{}}
\toprule
Stage & Implementation details \\
\midrule
Initialization & Construct structured objects, reference frames,
and competing spatial hypotheses. \\
Planning & Propose camera actions and predict observable outcomes
under competing hypotheses. \\
Camera motion & Execute world-up rotations and camera-relative
translations with matched MOVE/HOLD controls. \\
Observation & Associate generated observations with spatial
relations, visibility, and reference frames. \\
Search screening & Select grounded observations using
answer-response differences. \\
Refinement & Evaluate relation-specific evidence under the
current visual context to replace or supplement views. \\
Final evidence & Provide selected generated views and their
action descriptions for final QA. \\
\bottomrule
\end{tabularx}
\end{table}

The initial camera-to-world pose uses a $-20^\circ$ pitch. A yaw
left-multiplies camera orientation about world up (positive yaw turns
right); translation follows the normalized horizontal projection of
camera forward, in nonmetric relative units. Each primitive uses four
interpolation steps. MOVE and HOLD share the parent trajectory,
reference image, SVC seed, diffusion parameters, and sampled frame
indices; HOLD repeats the terminal parent pose during the extension.
The trajectory cache key includes the reference-image digest and sampled
camera matrices rounded to five decimal places.

The observation model sees at most eight new-segment pose samples and
can return at most two claims, each tied to an actual sampled frame
index, a relation ID, a hypothesis ID or null, target visibility, and
reference-frame validity. Only responsive, grounded claims enter the
evidence pool. The score gate is $\rho(v)>\delta_\rho=0.03$; duplicate
frame hashes and incompatible witnesses are rejected. The search state
tracks unresolved and conflicting claims by lineage.

\subsection{Refinement and Final-Answer Interface}
\label{sec:supp-final-protocol}

The relation scorer computes conditional support for competing spatial
hypotheses using teacher-forced token log-likelihoods. Candidate views
are evaluated through matched MOVE/HOLD comparisons within the current
visual context. During refinement, compatible candidates are reassessed
while holding the remaining selected evidence fixed. A candidate
replaces an existing view when it provides stronger positive support
for the target spatial relations. The refinement procedure may also
supplement the evidence set with additional informative observations.
Selected MOVE views are then organized for final question answering.

Final QA uses the recorded \texttt{answer\_scaling} formatter: ordered
original RGB, question, answer choices, selected camera programs and
sampled-frame descriptions, and the corresponding retained MOVE images.
HOLD images, hypothesis tables, planning rationales, intermediate scores,
and search messages are not forwarded as history. The InternVL wrapper
calls \texttt{model.chat} with \texttt{history=None}.

The final-answer prompt includes the instructions
``You should output the exact answer from the choices.''
and ``Your final line must only include the exact answer
choice.'' The answer parser extracts the final prediction
from the model output.

\subsection{RefS-Bench Geometric Construction Details}
\label{sec:supp-data}

The main paper already presents RefS-Bench's task distribution,
geometric bearing calculation, and overall view-pair constraints.
We further give additional correspondence and ambiguity
thresholds used to construct geometric reference answers.

Current and earlier RGB-D observations are taken from the same
ARKitScenes capture, with candidate time gaps of 0.3--4 seconds,
relative rotation at most $20^\circ$, translation at most $0.5$ m,
and pitch/roll difference at most $4^\circ$. Valid depth is
back-projected using the recorded camera intrinsics and poses and
reprojected in both directions. Pair overlap must cover at least
65\% of each sampled source grid.

Mutual ratio-tested SIFT matches use ratio 0.7, reprojection tolerance
2.5 pixels, and depth tolerance $\max(0.08\,\mathrm{m},0.03z)$.
Each pair needs at least 18 verified matches distributed over eight
spatial cells; a landmark needs three local matches, 12-pixel border
clearance, and 22-pixel separation from other anchors. Question
generation requires a seven-pixel image-side margin and $7^\circ$
facing margin, and bounds hypothetical yaw by $27^\circ$.
A separate geometry checker recomputes the answer in the queried
reference frame. All geometric inputs are withheld from the evaluated
VLM; it receives only real RGB, markers, questions, and answer choices.

\section{Additional Mechanism Evaluation}
\label{sec:supp-mechanisms}

\subsection{Hypothesis-Guided Acquisition and Paired Ablations}
\label{sec:supp-hgs}

Main-paper Table~2 establishes the contributions of HGS, MOVE/HOLD,
and CVR to spatial reasoning accuracy. On RefS-Bench, paired
capture-group bootstrap intervals support the gains from HGS
(+2.83 percentage points (pp), 95\% CI [1.49, 4.18]), MOVE/HOLD
(+2.73 pp, [1.71, 3.76]), and CVR (+1.23 pp, [0.51, 1.97]).
We further examine how hypothesis-guided exploration affects
observation acquisition and evidence retention.
Table~\ref{tab:supp-paired} summarizes realized camera experiments
and final evidence usage across both benchmarks.

\begin{table}[t]
\centering
\caption{Realized exploration and retained visual evidence with
and without HGS. Camera experiments count matched MOVE/HOLD
executions, while image slots count generated views supplied
to final QA.}
\label{tab:supp-paired}
\footnotesize
\setlength{\tabcolsep}{3pt}
\begin{tabularx}{\linewidth}{@{}Xrr@{}}
\toprule
Measure & Without HGS & Full \method{} \\
\midrule
SAT-Real camera experiments & 804 & \textbf{782} \\
SAT-Real final image slots & 174 & \textbf{151} \\
RefS-Bench questions with views & 1,407 & 1,100 \\
RefS-Bench final image slots & 2,651 & \textbf{1,622} \\
\bottomrule
\end{tabularx}
\end{table}

The HGS ablation preserves the core inference pipeline, including
the frozen world model, downstream CVR, and final question answering.
On SAT-Real, full \method{} improves accuracy from 63.33\% to
71.33\% (+8.00 percentage points), while executing fewer camera
experiments and retaining fewer generated observations. On
RefS-Bench, restoring HGS increases accuracy from 41.00\% to
43.83\% (+2.83 percentage points), accompanied by a more compact
final visual context. These results highlight the effectiveness
of hypothesis-guided exploration in acquiring task-relevant
visual evidence.

The matched stationary control contributes to both exploration
and refinement. On SAT-Real, the full configuration achieves
71.33\% accuracy. Disabling HOLD during search reduces accuracy
to 66.67\%, while disabling it during refinement yields 68.67\%.
Removing HOLD from both stages further reduces accuracy to
66.00\%. These results demonstrate the complementary roles
of matched stationary observations in candidate acquisition
and evidence refinement.

\begin{figure*}[t]
\centering
\includegraphics[width=0.97\textwidth]{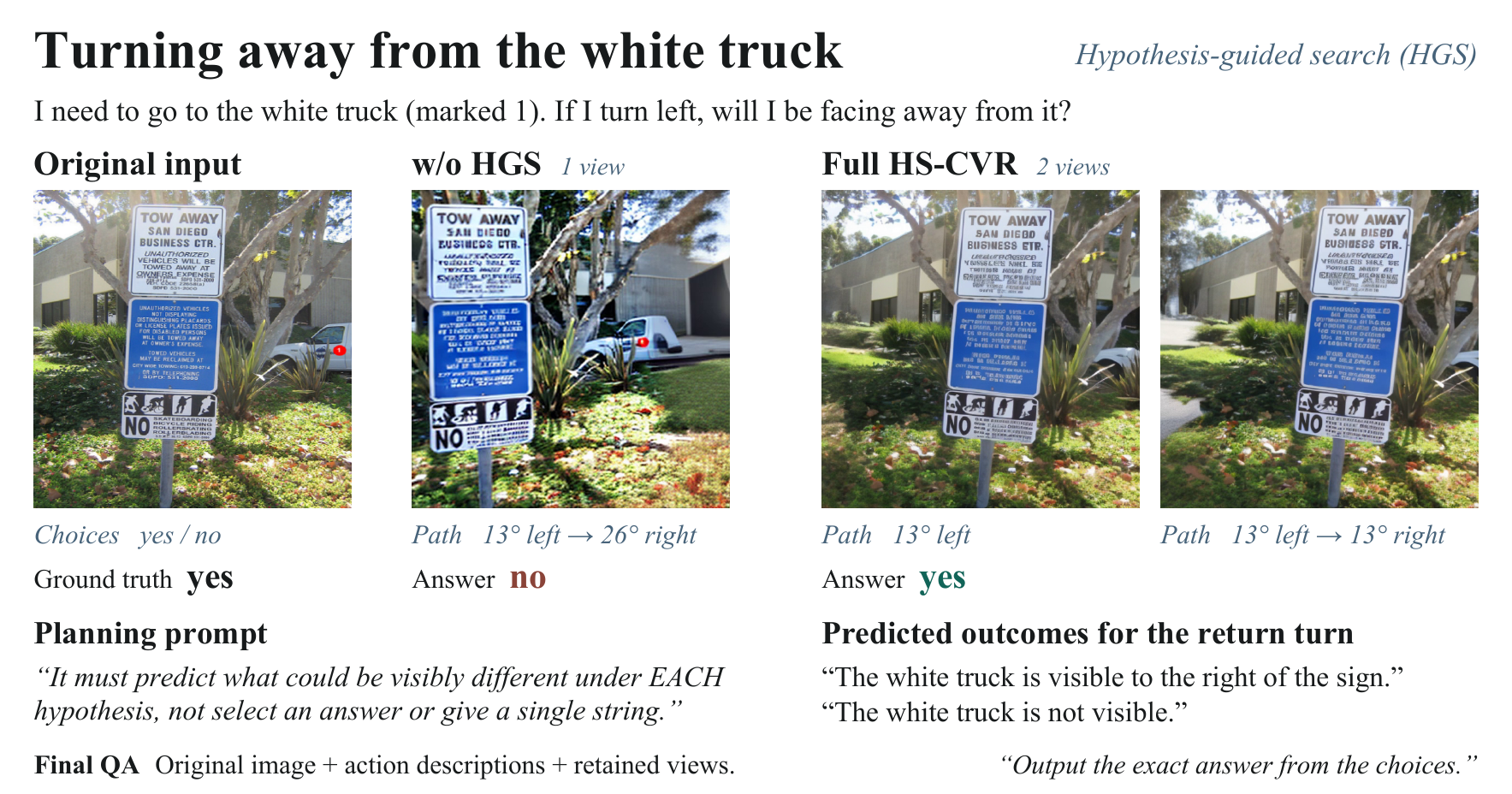}
\caption{\textbf{Recorded HGS-guided acquisition on SAT-Real.}
Both runs begin from the same original observation and initial camera
rotation, but choose different subsequent camera extensions.
The HGS-removed run answers ``no'', whereas full \method{} answers the
correct ``yes''. The improved panel includes the actual camera-action
sequence, selected generated views, and predicted observation outcomes.}
\label{fig:supp-hgs}
\end{figure*}

\subsection{Contextual View Refinement}
\label{sec:supp-scope}

To evaluate CVR independently of hypothesis-guided acquisition, we
remove refinement while retaining the frozen HGS search and its
candidate-generation process. On RefS-Bench, CVR improves accuracy
from 42.60\% to 43.83\%, providing an additional 1.23 percentage
points. On the 1,100 questions for which full \method{} retains
generated observations, CVR further increases accuracy from
47.55\% to 50.91\%, an improvement of 3.36 pp (95\% CI
[1.40, 5.33]).

\begin{figure*}[t]
\centering
\includegraphics[width=0.97\textwidth]{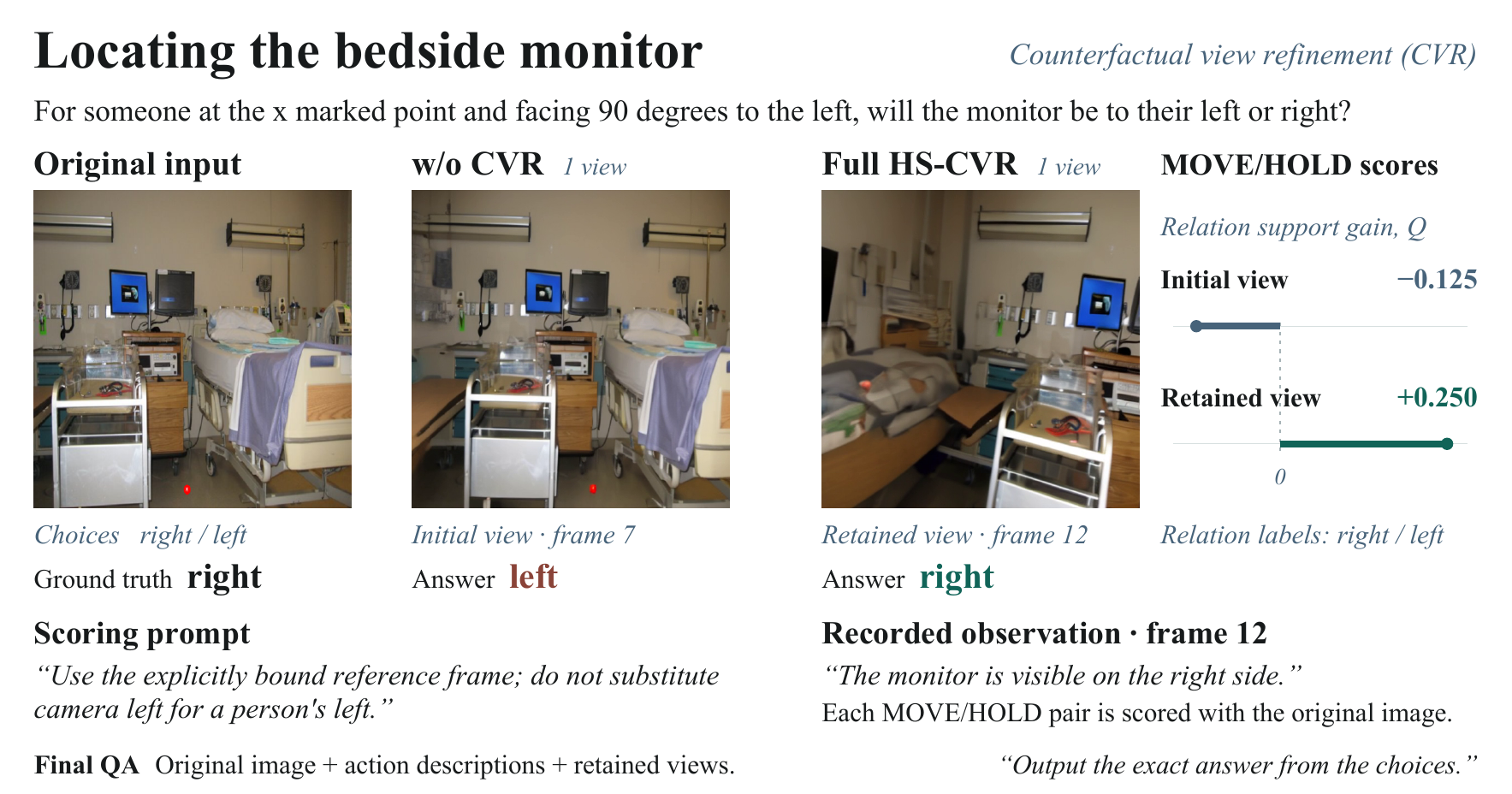}
\caption{\textbf{Relation-aware evidence selection at fixed image count.}
Both SAT-Real variants retain one generated observation for the same
monitor-direction question. CVR replaces the selected image, changing
the final answer from ``left'' to the correct ``right''. The revised
figure displays the relation-level MOVE/HOLD support and actual final-QA
evidence without changing the underlying execution.}
\label{fig:supp-cvr}
\end{figure*}

The refinement objective evaluates each candidate against its matched
stationary observation while conditioning on the other retained views.
Its compatibility check preserves the relation--hypothesis statements
registered in the evidence buffer. Across the frozen SAT-Real and
RefS-Bench executions, no initially registered statement is lost
between the initial and final buffers. This preserves the represented
task context while allowing CVR to update the selected observations
through context-conditional evaluation. Figure~\ref{fig:supp-cvr}
illustrates a recorded single-relation refinement with an identical
final image count.

\subsection{Incremental Value of Selected Generated Images}
\label{sec:supp-image-utility}

We evaluate the incremental utility of generated observations on
519 RefS-Bench questions from 411 capture groups. The CVR-selected
and unselected evidence sets contain the same number of images per
question, totaling 784 generated-image slots per condition. For each
set, we hold its corresponding camera-action text fixed and evaluate
the change in final QA accuracy when its generated images are included.

As shown in Table~\ref{tab:supp-selected}, adding CVR-selected images
increases accuracy from 36.80\% to 47.40\%, a gain of 10.60 percentage
points (pp) (95\% capture-group CI [6.04, 15.21]). Adding unselected
images changes accuracy from 40.46\% to 41.23\%, a gain of 0.77 pp.
The difference in the two within-set image gains is \textbf{9.83 pp}
(95\% CI [3.78, 16.00]). This comparison evaluates the added visual
information under each set's own fixed action descriptions, with image
counts matched per question.

\begin{table}[t]
\centering
\caption{Image-added QA utility on 519 RefS-Bench questions.
Selected and unselected evidence use the same per-question image
counts, totaling 784 slots per condition; action text is fixed
within each condition.}
\label{tab:supp-selected}
\footnotesize
\setlength{\tabcolsep}{3pt}
\begin{tabularx}{\linewidth}{@{}Xrrr@{}}
\toprule
Evidence set & Text (\%) & + Images (\%) & Gain (pp) \\
\midrule
CVR-selected & 36.80 & \textbf{47.40} & \textbf{+10.60} \\
Unselected & 40.46 & 41.23 & +0.77 \\
\bottomrule
\end{tabularx}
\end{table}

We further isolate the contribution of selected generated images on
the complete 3,000-question RefS-Bench. Both final-answer conditions
use the same completed HS-CVR executions, including hypothesis-guided
search, MOVE/HOLD generation, candidate evaluation, and contextual
refinement. They also preserve the original RGB observations, question,
answer choices, selected action descriptions and associated textual
information, as well as the final-answer formatter, decoding, and
parser. Only the selected world-model-generated MOVE images are
withheld from one of the two final QA inputs.

With the action text held fixed, restoring the selected images raises
accuracy from 41.13\% to 43.83\%, a gain of \textbf{2.70 pp}
(95\% capture-group CI [1.56, 3.85]). Among the 1,100 questions with
retained generated views, accuracy increases from 43.55\% to 50.91\%,
a gain of 7.36 pp. The remaining 1,900 questions have unchanged final
inputs. These results demonstrate that the generated views retained by
\method{} contribute task-relevant visual evidence beyond the selected
action descriptions, improving final spatial reasoning accuracy.

\begin{table}[t]
\centering
\caption{Controlled final-input image intervention on the complete
RefS-Bench (3,000 questions; InternVL3-14B). Both conditions share
the completed HS-CVR execution, original RGB, selected action text,
and final-answer protocol.}
\label{tab:supp-final-input}
\footnotesize
\setlength{\tabcolsep}{3pt}
\begin{tabularx}{\linewidth}{@{}Xr@{}}
\toprule
Final-QA evidence & Accuracy (\%) \\
\midrule
RGB + selected action text & 41.13 \\
RGB + same text + generated images & \textbf{43.83} \\
\midrule
Image-added gain & \textbf{+2.70 pp} \\
\bottomrule
\end{tabularx}
\end{table}

\section{Comparisons with Additional Methods}
\label{sec:supp-baselines}

To further evaluate the effectiveness and inference efficiency of
\method{}, we extend the main-paper comparisons with a reproduced
world-model-assisted spatial reasoning baseline, ViSA. We reproduce
its complete search and evidence evaluation pipeline using
InternVL3-14B and SVC, with a maximum search depth of four and
four candidates per level. Both methods are evaluated on identical
benchmark questions with aligned final-answer evaluation and parsing.

\subsection{Comparison with Existing Approaches}
\label{sec:supp-visa}

Table~\ref{tab:supp-visa} summarizes the comparison on SAT-Real
and RefS-Bench. On SAT-Real, \method{} achieves 71.33\% accuracy
compared with 68.67\% for ViSA. On the complete RefS-Bench,
\method{} achieves 43.83\% accuracy, compared with 42.07\% for
ViSA, improving accuracy by 1.77 percentage points.

Beyond accuracy, \method{} requires fewer world-model trajectory
requests and retains substantially fewer generated observations
for final question answering. On RefS-Bench, the average number
of world-model requests decreases from 23.82 to 5.83 per question,
while the average number of retained generated views decreases
from 15.98 to 0.54 per question.

Across all 3,000 questions, ViSA retains 47,925 generated views
for final QA, whereas \method{} retains only 1,622, corresponding
to a 96.62\% reduction in the final generated-image context.
These results demonstrate that \method{} achieves higher observed
spatial reasoning accuracy with more targeted exploration and a
substantially more compact visual context.

\begin{table}[t]
\centering
\caption{Comparison on SAT-Real and the complete RefS-Bench using
InternVL3-14B and SVC. WM/Q denotes average world-model trajectory
requests per question, and Views/Q denotes average generated views
retained for final QA.}
\label{tab:supp-visa}
\footnotesize
\setlength{\tabcolsep}{3pt}
\begin{tabularx}{\linewidth}{@{}Xrrr@{}}
\toprule
Method & Acc. (\%) & WM/Q & Views/Q \\
\midrule
\multicolumn{4}{@{}l}{\emph{SAT-Real}} \\
ViSA & 68.67 & 25.10 & 15.97 \\
\method{} & \textbf{71.33} & \textbf{10.43}
& \textbf{1.01} \\
\midrule
\multicolumn{4}{@{}l}{\emph{RefS-Bench}} \\
ViSA & 42.07 & 23.82 & 15.98 \\
\method{} & \textbf{43.83} & \textbf{5.83}
& \textbf{0.54} \\
\bottomrule
\end{tabularx}
\end{table}

\subsection{Inference Efficiency}
\label{sec:supp-cost}

We further evaluate the practical inference efficiency of
\method{} through measured execution time. The RefS-Bench
evaluation is conducted on A100 GPUs. For a direct runtime
comparison, we evaluate both pipelines on matched questions
using the same GPU model, with world-model cache reuse disabled.

As shown in Table~\ref{tab:supp-visa-latency}, \method{}
reduces average inference latency from 1,474.60 to
373.52 seconds per question on A100, achieving a
\textbf{3.95$\times$ speedup}.

These results demonstrate that the proposed exploration and
evidence refinement framework not only reduces the number of
retained generated observations but also improves practical
end-to-end inference efficiency.

\begin{table}[t]
\centering
\caption{Measured inference latency on A100 GPUs using matched
RefS-Bench questions, with world-model cache reuse disabled.
Latency is reported in seconds per question.}
\label{tab:supp-visa-latency}
\footnotesize
\setlength{\tabcolsep}{5pt}
\begin{tabular}{@{}lrr@{}}
\toprule
Method & Latency (s/Q) & Speedup \\
\midrule
ViSA & 1,474.60 & 1.00$\times$ \\
\method{} & \textbf{373.52} & \textbf{3.95$\times$} \\
\bottomrule
\end{tabular}
\end{table}

\subsection{Evaluation with a Stronger Backbone}
\label{sec:supp-strong-backbone}

We further evaluate \method{} with Qwen3.5-27B on the complete
RefS-Bench. The method achieves 77.80\% accuracy while retaining
only 3,823 generated-image slots for final QA.

For comparison, MindJourney achieves 77.20\% accuracy with
51,633 retained image slots. Although both methods use generated
observations on approximately the same number of questions,
\method{} reduces the final generated-image context by
\textbf{92.60\%}.

These results demonstrate that \method{} maintains comparable
spatial reasoning accuracy with a stronger VLM backbone while
substantially reducing the number of generated views retained
for final question answering.

\section{RefS-Bench Examples}
\label{sec:supp-bench-examples}

This section presents one illustrated example from each of the five
RefS-Bench task families. Each example contains two real observations
of the same scene, with Image~2 representing the earlier viewpoint
and Image~1 representing the current viewpoint. Annotated landmarks
highlight correspondences across the observations, while geometric
diagrams illustrate the spatial relationships underlying the reference
answers. Together, these examples demonstrate how different types of
spatial questions require reasoning across viewpoints, observer
orientations, and reference frames.

The examples follow a consistent visual organization to make their
spatial reasoning processes interpretable. Each panel presents the
task question, the corresponding RGB observations, and a geometric
illustration of the required reasoning operation. Landmark annotations
and enlarged image patches help establish the correspondence between
stationary scene elements across views. The geometric diagrams then
show how these correspondences support the requested spatial judgment.
This organization separates the recognition of common landmarks
from the interpretation of their positions under the reference frame
specified by each question.

An important characteristic of cross-view spatial reasoning is that
the apparent position of a landmark depends on the observer's
viewpoint and orientation. A stationary object may appear on different
sides of the image center as the camera rotates or changes position.
Consequently, the same physical configuration can produce different
image-plane relationships across observations. The illustrated
examples make these changes explicit through corresponding landmarks,
image-center references, and geometric transformations. This provides
a consistent basis for interpreting spatial relationships across
the current, earlier, and hypothetical viewpoints.

The five task families introduce different forms of spatial
transformation. Bearing Transition examines how landmark directions
change between observations, including transitions across the
observer's forward axis. Motion and Tracking combines changes in
observer orientation with the relative positions and distances of
scene landmarks. Relative Perspective introduces a hypothetical
heading while preserving the observer's position. Goal Constraint
Planning requires identifying a heading that satisfies multiple
directional relationships simultaneously. Reference-Frame Composition
combines judgments expressed in different reference frames, requiring
the corresponding geometric relationships to be evaluated and
integrated into a single answer.

The visual annotations further clarify the reasoning requirements
of these tasks. Corresponding landmark labels identify the same
physical scene elements in both observations. Enlarged patches and
white rings highlight their locations, while center lines and
directional indicators illustrate changes in relative bearing.
Angular measurements and pixel offsets provide geometric references
for interpreting the illustrated transformations. For hypothetical
rotations, the diagrams distinguish the original camera orientation
from the imagined forward direction. For compositional questions,
they show how individual spatial constraints are evaluated in their
respective frames before being combined.

Each example consequently highlights a distinct reasoning challenge.
Bearing Transition requires identifying changes in directional
relationships across viewpoints. Motion and Tracking requires
combining observer motion with updated landmark relationships.
Relative Perspective requires reasoning under an imagined observer
orientation. Goal Constraint Planning requires satisfying multiple
spatial constraints under a common heading. Reference-Frame
Composition requires integrating relationships defined in different
coordinate frames. These examples illustrate the diversity of
geometric operations represented in RefS-Bench and provide
interpretable demonstrations of the spatial reasoning capabilities
evaluated by its five task families.

\subsection{Bearing Transition}
\label{sec:supp-example-bt}

\begin{figure*}[t]
\centering
\includegraphics[width=0.96\textwidth]{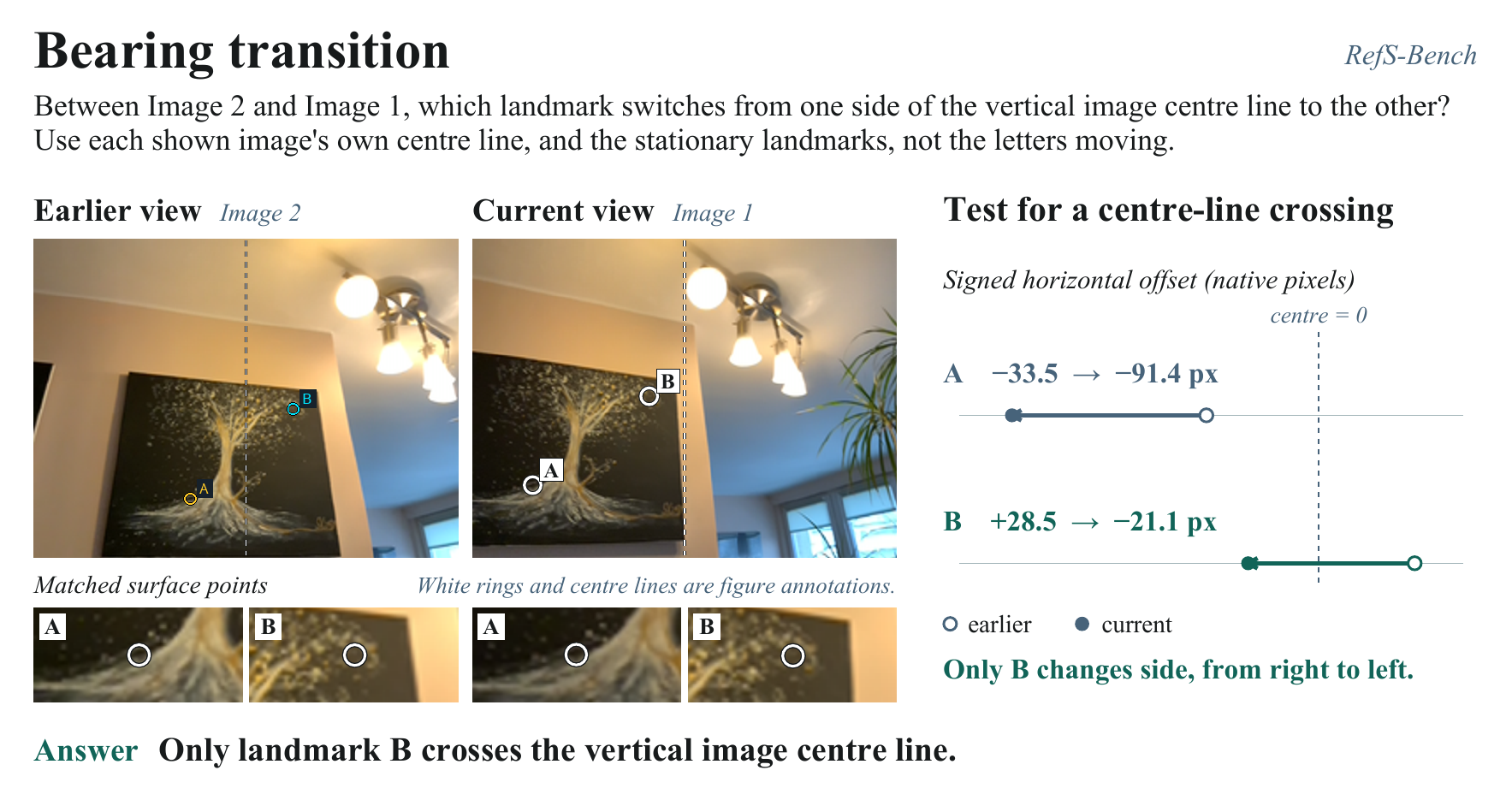}
\caption{\textbf{RefS-Bench: Bearing Transition.} Relative to the center line in each image, B crosses from right to left while A remains on the left.}
\label{fig:supp-bt}
\end{figure*}

Bearing Transition asks the model to compare a landmark's position
across two observed camera views. In Fig.~\ref{fig:supp-bt}, two
stationary landmarks are identified in both images and assessed
relative to each image's \emph{own} vertical center line. Landmark
A remains on the same side while B crosses from right to left.
This checks whether the model can track landmark identity and apply
an image-relative reference separately at both timestamps, rather
than treating changes in image position as changes in object identity.

A center-line crossing is evaluated for a landmark tracked across
the two images, not for an object whose apparent size or surrounding
pixels have changed. For instance, A is left of center in both
observations, so its signed displacement can change without changing
its side. B is the only annotated landmark whose offset changes sign.
The example separates a visible change in horizontal bearing from
an assertion that a stationary landmark moved in the room; the
question asks for the former. The same convention also explains why
using the center line of only one image to judge both views would
produce an incorrect comparison.

\subsection{Motion and Tracking}
\label{sec:supp-example-mt}

\begin{figure*}[t]
\centering
\includegraphics[width=0.96\textwidth]{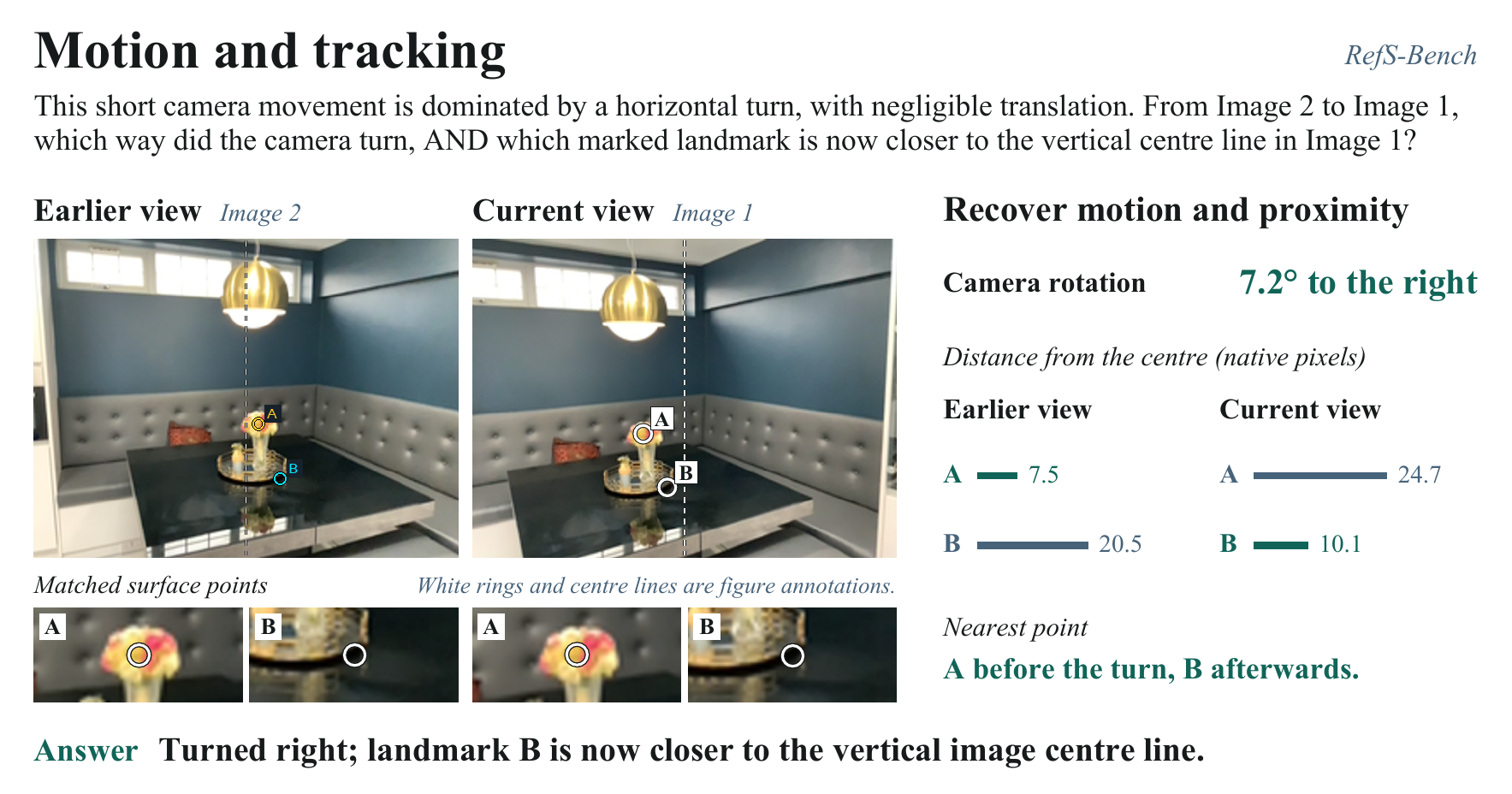}
\caption{\textbf{RefS-Bench: Motion and Tracking.} The camera turns $7.2^\circ$ right; B is closer than A to the center line in the current image.}
\label{fig:supp-mt}
\end{figure*}

Motion and Tracking combines a judgment about the camera trajectory
with an updated landmark relation. Figure~\ref{fig:supp-mt} depicts
a predominantly horizontal camera turn with negligible translation.
The model must infer the turning direction while keeping A and B
consistent across the views, then identify which point is closer to
the current center line. Both parts are required to select the full
answer, so a single-view left/right guess is insufficient.

The trajectory and image-center judgments use different cues.
The turn is a property of the relative camera headings, whereas
closeness to the center line is measured separately in the current
image. In the illustrated view pair, A is closer to center in the
earlier image and B is closer in the current image. A model must
combine the turn direction with the \emph{updated} proximity relation
to select the composite answer. The annotations make it possible to
check each clause without treating a change in image offset as a
translation of the marked scene point.

\subsection{Relative Perspective}
\label{sec:supp-example-rp}

\begin{figure*}[t]
\centering
\includegraphics[width=0.96\textwidth]{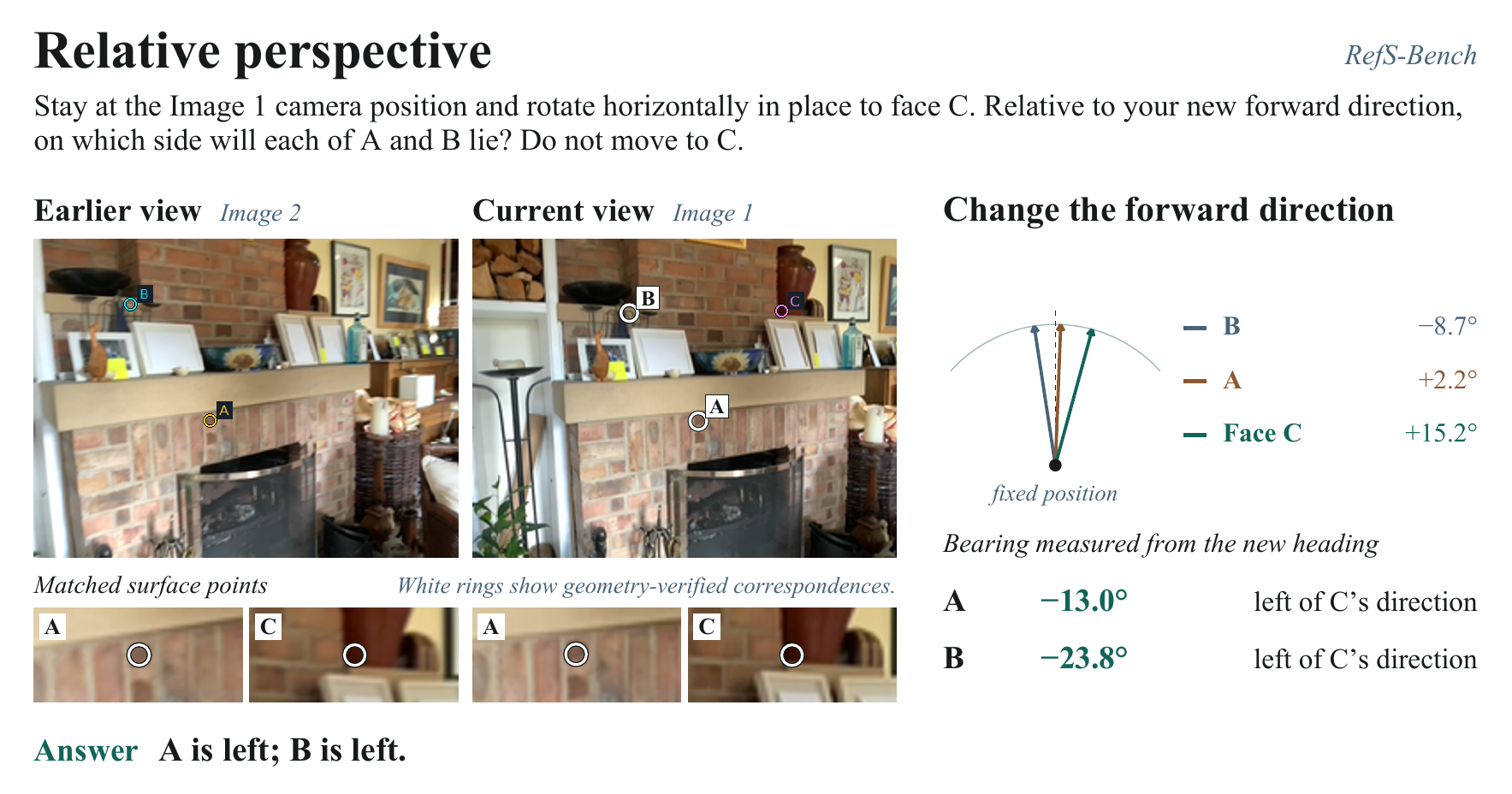}
\caption{\textbf{RefS-Bench: Relative Perspective.} The observer
rotates in place to face C. In the original frame, A and B have
bearings $+2.2^\circ$ and $-8.7^\circ$, while C is at
$+15.2^\circ$. After the reference-frame change, their bearings are
$-13.0^\circ$ and $-23.8^\circ$; therefore both landmarks lie to
the observer's left. The location of the observer is unchanged.}
\label{fig:supp-rp}
\end{figure*}

Relative Perspective introduces a hypothetical observer heading
\emph{without} changing the observer's position. The viewpoint in
Fig.~\ref{fig:supp-rp} is first grounded in the two observed images;
the question then asks the observer to face landmark C while remaining
at the current camera location. The positions of A and B are judged
relative to the newly imagined forward axis, not relative to the
original camera's horizontal image coordinates.

In this family, the real images establish the landmark identity
and their directions from the current observer. The subsequent
rotation is a \emph{question-specified operation}, not an additional
recorded camera observation. The heading toward C becomes the new
forward axis. Once that axis is fixed, A and B must both be evaluated
relative to it; neither landmark changes world position during the
imagined turn. Consequently, reading A or B from its horizontal
position in the current RGB alone skips precisely the frame change
that determines the answer.

\subsection{Goal Constraint Planning}
\label{sec:supp-example-gp}

\begin{figure*}[t]
\centering
\includegraphics[width=0.96\textwidth]{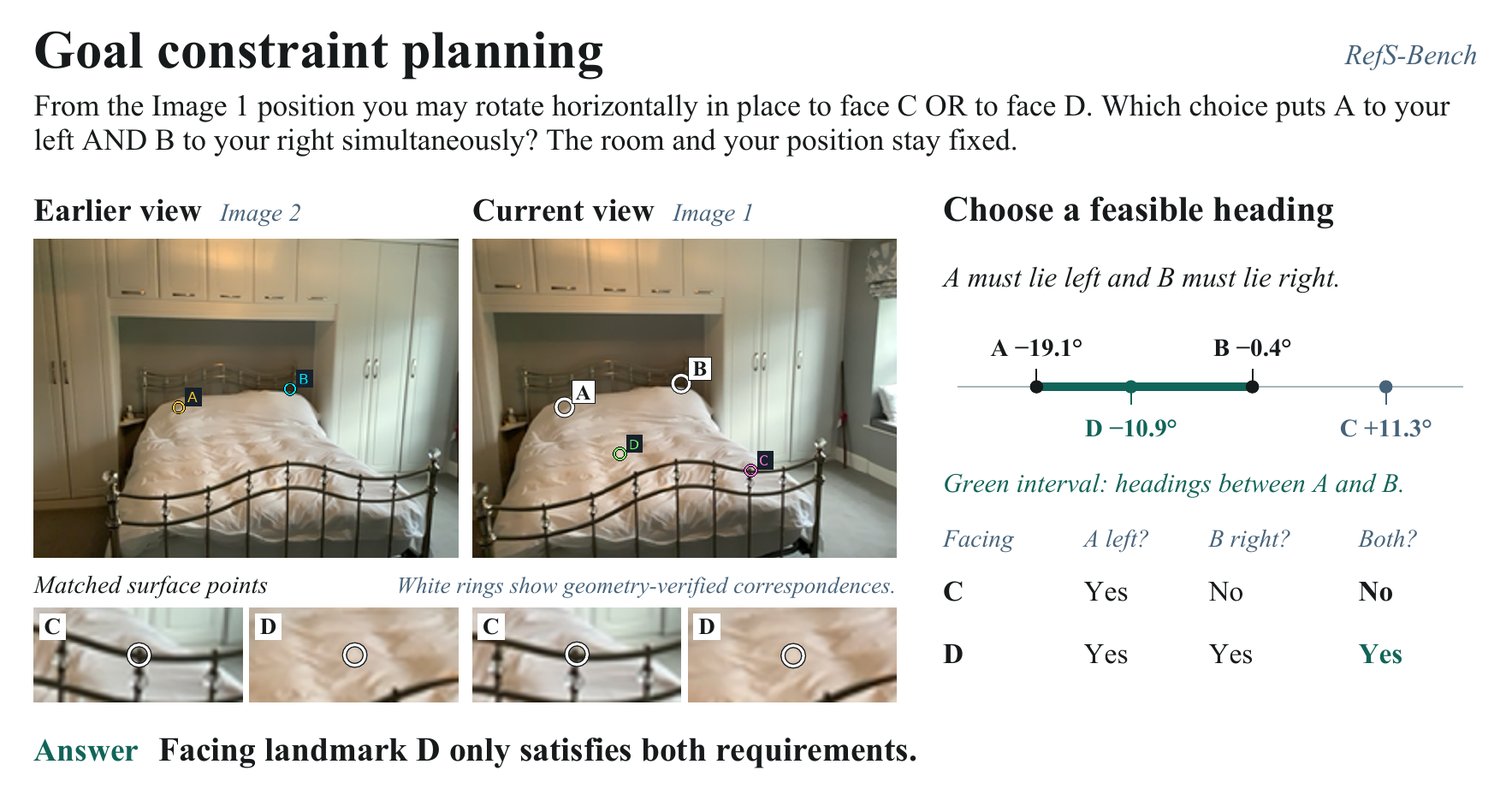}
\caption{\textbf{RefS-Bench: Goal Constraint Planning.} From a fixed
position the observer can face C or D. Facing C satisfies the
condition on A but not on B; facing D places A to the left and B to
the right simultaneously. The highlighted feasible heading interval
shows why only D satisfies the joint constraint.}
\label{fig:supp-gp}
\end{figure*}

Goal Constraint Planning requires the model to satisfy more than one
spatial condition under the \emph{same} proposed heading. In
Fig.~\ref{fig:supp-gp}, the observer may face C or D from the current
position. The target condition is that A lie to the observer's left
and B to the right. Checking each constraint separately is not
enough: both must hold simultaneously for one candidate heading.

The choice is not made by satisfying the two side conditions
with two different headings. Each proposed heading defines one
forward axis and thus one consistent left/right partition of the
surrounding landmarks. Both required relations must be checked under
that \emph{same} partition before the heading is accepted. In the
example, C does not satisfy the joint predicate, whereas D does.
This makes the final choice auditable as a conjunction of two
geometric checks rather than a preference for the landmark that
appears nearer or more central in one of the observed photographs.

\subsection{Reference-Frame Composition}
\label{sec:supp-example-rc}

The cross-frame character of this task is clearest when the two
clauses are written as independent checks before combining them.
The side of A is defined by the observer's \emph{new} forward axis
after facing B, while ``above C'' refers to the \emph{unrotated}
current RGB image. Both operations use corresponded scene landmarks,
but their axes and coordinate systems differ. The compositional
step is to preserve that distinction until each predicate is
resolved; otherwise the model could answer one clause correctly
and still choose the wrong joint option.

\begin{figure*}[!t]
\centering
\includegraphics[width=0.96\textwidth]{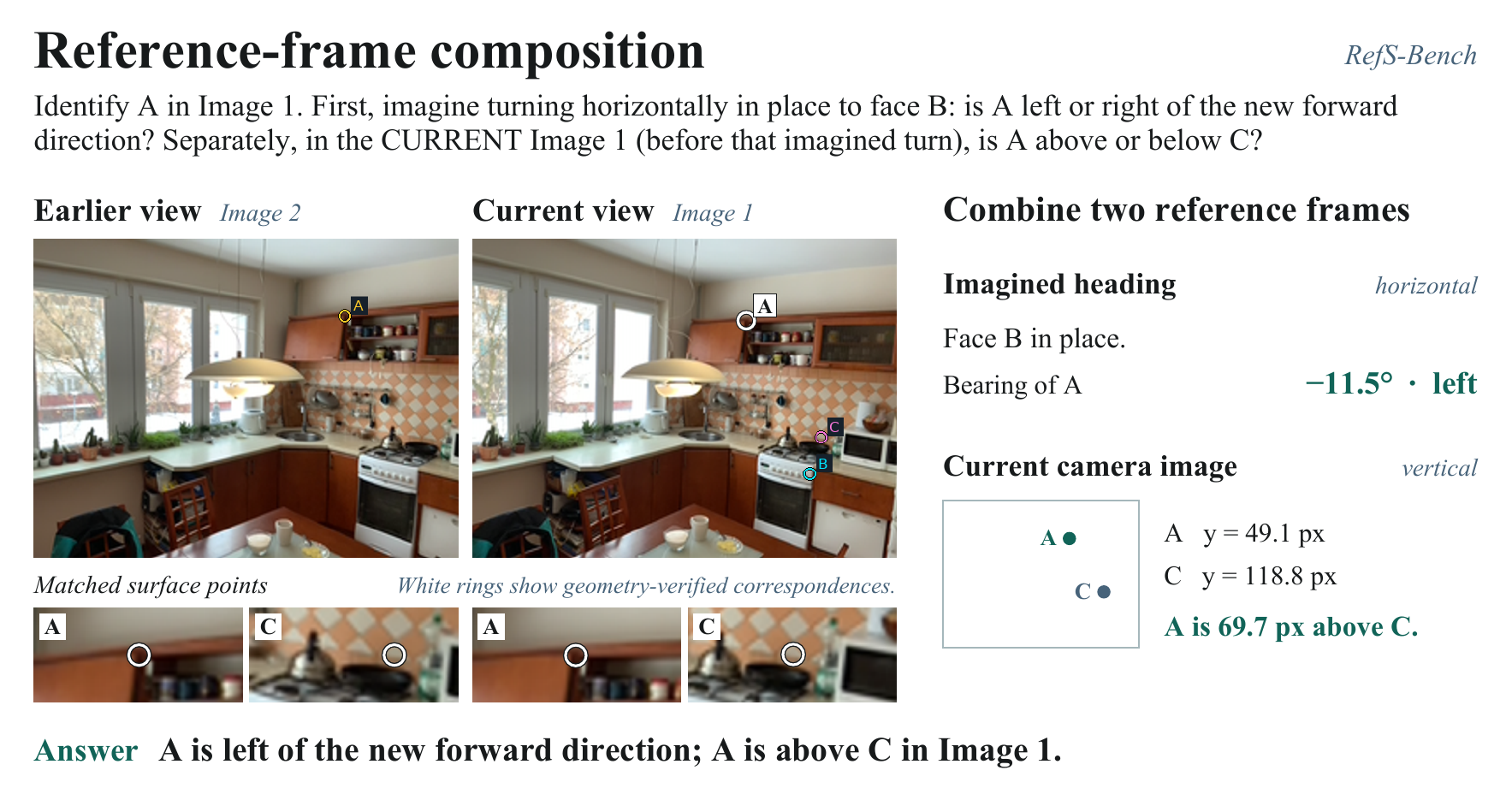}
\caption{\textbf{RefS-Bench: Reference-Frame Composition.}
After hypothetically facing B, A has a horizontal bearing of
$-11.5^\circ$ and is therefore left of the new forward direction.
Separately, A is at vertical image coordinate 49.1 pixels and C at
118.8 pixels in the original current view, so A is 69.7 pixels
above C. The correct answer combines these two differently grounded
relations.}
\label{fig:supp-rc}
\end{figure*}

Reference-Frame Composition requires combining statements that belong
to \emph{different} reference frames. In Fig.~\ref{fig:supp-rc}, the
first relation concerns the horizontal side of A after the observer
imagines facing B. The second concerns the vertical ordering of A
and C in the \emph{original current image}, before that imagined turn.
The two questions must not be collapsed into a single camera frame.

The illustrated instance can be checked as two separate predicates.
First, the landmark marked A is identified across the real RGB views,
and the direction toward B is used to define the hypothetical observer
heading. With the observer's position fixed, the horizontal bearing
of A is $-11.5^\circ$ relative to that heading, so its signed lateral
coordinate is on the left. The hypothetical turn does not imply a
new camera translation or a change to the room geometry. Second,
A and C are compared \emph{in the current original image}, where
their vertical pixel positions are 49.1 and 118.8, respectively.
Because native image coordinates increase downward, A is 69.7 pixels
above C. The final answer is the conjunction of these two facts;
neither clause is evaluated in the other clause's reference frame.

This case also illustrates how the reference labels can be checked
without using a VLM prediction as the label. The observed RGB pair
provides visible correspondences, while the recorded camera geometry
supplies the hypothetical horizontal reference direction. The
vertical comparison is separately obtained from the marked current
image. The annotation panel exposes both intermediate quantities,
allowing the reader to audit the reasoning sequence rather than
accepting an unsupported final multiple-choice label. None of the
signed-angle or pixel-distance annotations is an additional numerical
input to the evaluated model.

The distinction is important for interpreting failures on this family.
An answer can fail even when the model recognizes every marked point:
it may attach the hypothetical heading to the wrong observer,
conflate the original image axes with the imagined axes, or apply a
horizontal relation to the above/below clause. Conversely, a model
can produce the correct left/right direction for A under the new
heading but still fail the joint answer by reversing the vertical
order of A and C. Thus, this family tests whether two valid spatial
statements are maintained in their \emph{specified} frames and
combined only after both have been established. The five preceding
panels use the same principle: each reference answer has a visible
landmark correspondence and an explicit task-specific geometric
check, but the required reference operation differs by family.

In particular, the final example deliberately involves two distinct
uses of the reference frame. A left/right answer obtained from an
imagined yaw cannot be reused to infer above/below ordering in the
current RGB frame. Conversely, the unmodified vertical image
coordinates do not determine the sign of the bearing under the
imagined heading. The recorded $-11.5^\circ$ horizontal bearing and
69.7-pixel vertical displacement are independent checks of the two
clauses; the correct choice satisfies both. The fully annotated panel
in Fig.~\ref{fig:supp-rc} shows their visual and geometric provenance.

The illustration sequence is therefore best read as a progression
of reference operations on matched real observations. The first
family compares the signs of two offsets in two camera frames. The
second relates a recorded camera turn to a new image-center relation.
The third and fourth introduce a hypothetical heading at a fixed
observer position, first for individual sides and then for a joint
constraint. The fifth combines an imagined heading with a relation
that remains explicitly tied to the original image. Every panel
states its own question, annotated correspondence, and worked answer
check, so the distinction among the five task types is visible
without introducing additional experimental claims or model inputs.

\subsection{Cross-View Input Analysis}
\label{sec:supp-crossview-control}

To further evaluate the contribution of cross-view observations,
we conduct a controlled input study on 250 questions, evenly
sampled across the five RefS-Bench task families. Using
InternVL3-14B, we compare four input configurations:
question text only, the current view (Image~1), the earlier
view (Image~2), and both real views. All configurations share
the same question, answer choices, final-answer prompt, and
decoding procedure, differing only in the available visual
observations.

\begin{table}[t]
\centering
\caption{Cross-view input analysis on 250 questions covering
all five RefS-Bench task families. All settings use the same
InternVL3-14B backbone and final-answer protocol.}
\label{tab:supp-crossview}
\footnotesize
\setlength{\tabcolsep}{4pt}
\begin{tabular*}{\columnwidth}{@{\extracolsep{\fill}}lr@{}}
\toprule
Input configuration & Accuracy (\%) \\
\midrule
Text only & 29.20 \\
Image~1 only (current) & 34.00 \\
Image~2 only (earlier) & 28.80 \\
Both real images & \textbf{41.20} \\
\bottomrule
\end{tabular*}
\end{table}

As shown in Table~\ref{tab:supp-crossview}, combining both
observations achieves 41.20\% accuracy, outperforming the
current-view-only setting by \textbf{7.20 percentage points}
and the earlier-view-only setting by \textbf{12.40 points}.
The improvement indicates that the two observations provide
complementary information for spatial reasoning.

These results further support the design of RefS-Bench,
where recognizing corresponding landmarks across viewpoints
and interpreting their relationships under the specified
reference frames are important aspects of the evaluated tasks.
Providing both views enables the model to integrate spatial
information across observations and achieve more accurate
predictions.

\subsection{Reading the Illustrated Reference Answers}
\label{sec:supp-example-reading}

The five panels follow the same reading order: identify the marked
landmark across the two real observations, choose the coordinate
frame requested in the question, evaluate the indicated spatial
relation, and finally match the result to the available answer
choices. The annotations make each stage visible. In particular,
a marker letter is an identity cue and not itself a signed direction;
its side or height must be determined in the appropriate frame.

For Bearing Transition, the pertinent comparison is between two
signed offsets with respect to two image-center lines. A change in
the magnitude of the offset does not imply a side change unless its
sign also changes. Motion and Tracking adds a separate camera-motion
judgment before asking which correspondence is nearer to the
\emph{current} center line. In both cases, the earlier RGB is used
to establish the temporal relation, not as a substitute for the
current reference frame.

Relative Perspective and Goal Constraint Planning use a different
kind of operation: the observer imagines a heading from the recorded
current position. The annotated scene geometry remains fixed. For
Relative Perspective, the sides of the queried landmarks are then
read against the forward direction toward the named target. For
Goal Constraint Planning, each proposed heading must be evaluated
against both target conditions before a single answer is chosen.
It is not enough to satisfy one relation under each of two different
candidate headings.

Reference-Frame Composition demonstrates why the interpretation of
one clause must not silently change the frame of another. Turning
toward B establishes the horizontal left/right axis for the first
clause, but the second clause still refers to vertical ordering
in the original current image. The final multiple-choice answer
combines two independently established relations, one using the
imagined horizontal heading and one using the original image plane.
The corresponding annotations in Fig.~\ref{fig:supp-rc} make the
frame change and the unmodified vertical comparison separately
inspectable.


\end{document}